\documentclass{article}

\usepackage[letterpaper,top=2cm,bottom=2cm,left=3cm,right=3cm]{geometry}
\usepackage{parskip}
\usepackage{microtype}
\usepackage{graphicx}
\usepackage{booktabs}
\usepackage{array}
\usepackage{adjustbox}
\usepackage{caption}
\usepackage{amsmath}
\usepackage{amssymb}
\usepackage{pifont}
\usepackage{tikz}
\usepackage{natbib}
\usepackage{hyperref}
\usepackage{xurl}

\definecolor{figblue}{rgb}{0.21,0.49,0.74}
\definecolor{linkpink}{HTML}{D33682}
\hypersetup{
  colorlinks=true, citecolor=blue, linkcolor=blue, urlcolor=linkpink,
  pdftitle={Reusing Parallel Drafters Across Models and Tokenizers for Speculative Decoding},
  pdfauthor={Kai Syun Hou, James Kwok}
}

\let\cite\citep
\AtBeginDocument{{\ttfamily\hyphenchar\font=`\-}}
\newlength{\tauw}\newlength{\spw}
\newcommand{\bh}[1]{\makebox[\linewidth][c]{\bhsize #1}}
\newcommand{\bhsize}{}
\newcommand{\refcell}[1]{\textcolor{black!65}{#1}}

\title{Reusing Parallel Drafters Across Models and Tokenizers for Speculative Decoding}
\date{}

\author{
  Kai Syun Hou \qquad James Kwok \\ \\
  HKUST
}



\begin{document}
\maketitle

\begin{abstract}
Parallel drafters such as DFlash achieve state-of-the-art speedups in speculative decoding. 
However, they are target-specific because they condition on the hidden states of the target LLM. 
Training a new drafter from scratch for every target is costly, 
while new LLMs are released frequently. 
We therefore propose DraftPort, 
a simple method that reuses trained DFlash drafters for new targets. 
With a small calibration set, 
DraftPort learns an affine map from the new target's hidden states to those the drafter was trained on. 
It also supports targets with a different tokenizer by pairing the tokens that end at the same character. 
This simple method 
is enough to transfer a drafter across model families.
A DFlash drafter trained for Qwen3-4B accelerates 
Ministral-3-14B by 2.3--2.6$\times$ on average without further training.
Training a drafter from scratch requires about 87$\times$ 
the compute of our adaptation to reach the same speedup.
On targets that already have their own DFlash drafters,
the reused drafters nearly match the speedups of these dedicated drafters.
\end{abstract}

\section{Introduction}
\label{sec:intro}
Large language models (LLMs) generate text one token at a time,
which makes inference slow.
Speculative decoding \cite{leviathan2023fast,chen2023accelerating}
addresses this problem with a lightweight drafter.
The drafter proposes multiple tokens,
and the target LLM verifies them in a single forward pass
without changing its output distribution.
Recently, parallel drafters such as DFlash \cite{dflash}, DSpark \cite{dspark}, and DFlash2 \cite{dflash2}
have achieved state-of-the-art speedups 
due to their low drafting latency.

However, these parallel
drafters are target-specific
because they condition on the hidden states of the target as context features.
A new drafter is typically trained from scratch for each target.
This process is costly.
For example, DFlash regenerates the responses of about 800K training samples with the target
and trains the drafter for six epochs.
LLM research is moving fast, and new LLMs are released frequently.
Individual users often cannot afford 
the cost of training a drafter for every new target.
A readily available drafter would also benefit workloads 
that generate many responses with a new target,
such as synthetic data generation \cite{selfinstruct,openthoughts}
and reinforcement learning \cite{nemorlsd,efficientrollout,draftcotrain},
where rollouts can take over 75\% of the training time \cite{respec}.
A natural idea is to use a small standalone LM as the drafter \cite{tli,tokentiming,omnidraft},
which does not need to be trained from scratch for each target.
However, such LMs take longer to draft and achieve lower speedups than DFlash drafters.
Therefore, we aim to reuse trained DFlash drafters for new targets
instead of training new ones from scratch.

Our key observation is that a DFlash drafter depends on 
its target mainly through the hidden states it reads.
Based on this observation, we propose DraftPort,
a simple method that adapts a trained DFlash drafter to a new target.
DraftPort learns an affine map between the two spaces with a small calibration set.
It also supports targets with a different tokenizer
by pairing the tokens that end at the same character.

We evaluate DraftPort on Ministral-3-14B,
which has no released parallel drafter 
and uses a different tokenizer from our adapted DFlash drafter.
The adapted drafter achieves average speedups of $2.60\times$ under greedy decoding
and $2.33\times$ under stochastic sampling,
outperforming existing methods that do not train a drafter from scratch.
On targets with released DFlash drafters,
our adapted drafters retain 95--102\% of their average speedups.
Reusing a trained DFlash drafter is also 
more compute-efficient than training a new one from scratch.
On Ministral-3-14B, DraftPort requires about $87\times$ less compute to reach the same speedup.
With further training, the reused drafter consistently outperforms
the one trained from scratch under the same compute.

\section{Related Work}
\label{sec:related}

\subsection{Speculative Decoding and Parallel Drafters}
Speculative decoding \cite{leviathan2023fast,chen2023accelerating} 
accelerates LLM inference by using a lightweight drafter 
to propose multiple tokens for parallel verification by the target LLM, 
while preserving the target's output distribution.
These works use a smaller version of the target LM as the drafter.
To improve draft accuracy, EAGLE \cite{eagle,eagle3} 
conditions the drafter on the target's hidden states
to leverage the rich context information.
However, these drafters are autoregressive
and need one forward pass per draft token.

Parallel drafters reduce this drafting cost by 
proposing multiple tokens in a single forward pass.
PARD \cite{pard} adapts a small pretrained autoregressive LM into a 
parallel drafter.
PARD-2 \cite{pard2} 
further enables the drafter to optionally condition on target features,
by randomly dropping target features during training.
DiffuSpec \cite{diffuspec} uses a pretrained diffusion LM as the drafter.
DART \cite{dart} and DFlash \cite{dflash}
predict
multiple tokens in parallel conditioned on target hidden states.
DART uses a single-layer causal transformer
with \(n\)-gram-based tree pruning.
DFlash uses a lightweight multi-layer bidirectional transformer.
The substantial speedups achieved by DFlash have inspired
a line of follow-up work.
For example, DSpark \cite{dspark} and Domino \cite{domino}
augment the parallel drafter with a lightweight sequential head
to model dependencies among draft tokens.
DFlash2 \cite{dflash2} scores adjacent candidate tokens to select the drafted path.
DFlash and these works 
all train a drafter for one specific target.
Such a drafter is tied to that target and cannot be directly used with other targets.
In contrast, our work reuses a trained DFlash drafter for new targets,
and we allow the target to use a different tokenizer.

\subsection{Cross-Tokenizer Drafting and Drafter Adaptation}
Several methods 
are proposed to draft for a target that uses a different tokenizer.
TLI \cite{tli} restricts the draft proposal 
to tokens shared by the draft and target vocabularies.
TokenTiming \cite{tokentiming} 
uses dynamic time warping to align draft and target token sequences 
and transfer draft probabilities.
OmniDraft \cite{omnidraft} merges drafter tokens into target tokens 
through a cross-vocabulary n-gram cache
and adapts the drafter with online distillation.
These methods use standalone LMs as drafters and 
do not condition on the target's hidden states.
Therefore they cannot achieve the 
state-of-the-art speedups of DFlash.

Another line of work aims
to reduce the cost of obtaining a drafter
for a new target.
EDA \cite{eda} adapts a drafter trained for a base model to its fine-tuned variants.
However, it can only adapt a drafter to targets within the same model family.
Osprey \cite{osprey} first pre-trains a small LM 
with $\sim$500B tokens,
and uses it as initialization 
to train a drafter for each new target.
Both methods still require significant compute
for training the drafter.
In contrast, 
our method adapts an existing DFlash drafter
on a small calibration set in just about 76 A6000-minutes for a new target.

\section{Method}

\subsection{Preliminaries}
\label{sec:prelim}
Speculative decoding \cite{leviathan2023fast,chen2023accelerating} accelerates a target LLM with a cheaper drafter.
Decoding proceeds in rounds of drafting and verification.
In each round, the drafter proposes $\gamma$ tokens $u_1, \dots, u_\gamma$.
The target then scores all proposed tokens in a single forward pass to verify them.
Let $p_i(x)$ and $q_i(x)$ denote the probabilities 
that the target and the drafter assign to a token $x$ at the $i$-th proposed position.
The target computes $p_i$ from its logits with a sampling temperature $T$.
Greedy decoding ($T = 0$) always selects the token with the 
highest predicted probability,
while stochastic sampling ($T > 0$) draws tokens from $p_i$.
The target accepts each $u_i$ in order 
with probability
\begin{equation}
    \min\Big(1, \frac{p_i(u_i)}{q_i(u_i)}\Big)
    \label{eq:accept}
\end{equation}
and stops at the first rejection.
If $u_i$ is rejected, 
the target re-samples a bonus token from the residual distribution proportional to
$\max(0, p_i(x) - q_i(x))$.
If all $\gamma$ tokens are accepted, it samples the bonus token from $p_{\gamma+1}$.
This strategy keeps the output distribution identical to that of the target \cite{leviathan2023fast}.

DFlash \cite{dflash} drafts with a 
lightweight bidirectional transformer.
It takes a block of $B$ positions as input in each round.
The block contains the bonus token from the previous round as an anchor token, 
followed by $B-1$ masked tokens for drafting.
Using bidirectional attention within the block, 
the drafter predicts all $B-1$ masked tokens in a single forward pass, 
conditioned on the anchor token and the target's context features from preceding tokens.

The context features are built from the hidden states of the target.
The target has $L$ layers and hidden size $d$.
We denote the hidden state at token position $t$ from layer $\ell$ of the target by $\mathbf{h}^{(\ell)}_t \in \mathbb{R}^{d}$.
DFlash reads the hidden states from $K$ selected target layers $\ell_1, \dots, \ell_K$ 
and concatenates them into $[\mathbf{h}^{(\ell_1)}_t; \dots; \mathbf{h}^{(\ell_K)}_t] \in \mathbb{R}^{Kd}$.
It then projects the concatenated vector into the context feature:
\begin{equation}
    \mathbf{c}_t = \mathrm{RMSNorm}\big(\mathbf{W}_c\,[\mathbf{h}^{(\ell_1)}_t; \dots; \mathbf{h}^{(\ell_K)}_t]\big) \in \mathbb{R}^{d},
    \label{eq:ctx}
\end{equation}
where $\mathbf{W}_c \in \mathbb{R}^{d \times Kd}$ is a linear projection.
RMSNorm~\cite{rmsnorm} normalizes a vector to unit root mean square and then scales each dimension by a learned weight.
Suppose there are $n$ context tokens before the anchor token,
the $n$ context features are stacked 
into a matrix $\mathbf{C} = [\mathbf{c}_1, \dots, \mathbf{c}_n] \in \mathbb{R}^{d \times n}$.
Let $\mathbf{Z} \in \mathbb{R}^{d \times B}$ be the drafter's hidden states of the $B$ block positions.
DFlash injects $\mathbf{C}$ into the keys and values of its self-attention:
\begin{equation}
\begin{aligned}
    \mathbf{Q} &= \mathbf{W}_Q \mathbf{Z}, \\
    \mathbf{K} &= [\mathbf{W}_K \mathbf{C}, \mathbf{W}_K \mathbf{Z}], \quad
    \mathbf{V} = [\mathbf{W}_V \mathbf{C}, \mathbf{W}_V \mathbf{Z}],
\end{aligned}
\label{eq:kv}
\end{equation}
where $\mathbf{W}_Q$, $\mathbf{W}_K$, and $\mathbf{W}_V$ are the query, key, and value projections.
The queries come only from the block,
and the keys and values come from both the context features and the block.
The keys and values of the context features are computed once per token 
and stored in the KV cache of the drafter across decoding rounds.
The drafter reuses the target's token embedding and LM head,
and shares the same tokenizer as the target.

\subsection{Re-align the Context Features for New Target}
\label{sec:refit}
We refer to the target that a DFlash drafter was trained for as the source target.
Consider a new target LLM.
Its depth $L'$ and hidden dimension $d'$ are generally different from those of the source target.
Even when $d' = d$, 
its hidden states lie in a representation space that $\mathbf{W}_c$ was not trained on.
This makes it infeasible to apply a trained DFlash drafter to a new target off the shelf.

To address this problem,
we propose DraftPort, 
a simple method that quickly adapts an existing DFlash drafter to a new target
with a small calibration set.
DFlash reads the source target's hidden states at $K$ layers $\ell_1, \dots, \ell_K$.
We first map these layers proportionally to the new target by
\begin{equation}
    \ell'_k = \max\big(1, \mathrm{round}( \frac{\ell_k L'}{L}) \big), \quad k = 1, \dots, K.
    \label{eq:layer_map}
\end{equation}

Next, we collect hidden states from both the source and new targets on a small calibration set.
We take $N$ prompts from an instruction corpus,
and the new target regenerates the responses to these prompts.
We use its responses because the drafter will condition on the outputs of the new target at inference.
We then feed each prompt and its response to both targets.
Denote the hidden state 
of the new target's layer $\ell$ at token position $t$ 
by ${\mathbf{h}'}^{(\ell)}_t \in \mathbb{R}^{d'}$.
At each token position $t$, we have
\begin{equation}
\begin{aligned}
    \mathbf{x}_t &= [{\mathbf{h}'}^{(\ell'_1)}_t; \dots; {\mathbf{h}'}^{(\ell'_K)}_t] \in \mathbb{R}^{Kd'}, \\
    \mathbf{y}_t &= [\mathbf{h}^{(\ell_1)}_t; \dots; \mathbf{h}^{(\ell_K)}_t] \in \mathbb{R}^{Kd}.
\end{aligned}
\label{eq:pairs}
\end{equation}
Let $M$ be the total number of tokens.
We stack the pairs into 
$\mathbf{X} = [\mathbf{x}_1, \dots, \mathbf{x}_M]$ 
and $\mathbf{Y} = [\mathbf{y}_1, \dots, \mathbf{y}_M]$.
The drafter sees the hidden states of the source target 
only through $\mathbf{W}_c \mathbf{y}_t$ in \eqref{eq:ctx}.
We therefore learn an affine mapping that predicts $\mathbf{W}_c \mathbf{y}_t$ from $\mathbf{x}_t$:
\begin{equation}
    \min_{\mathbf{W}, \mathbf{b}} \;
    \big\| \mathbf{W} \mathbf{X} + \mathbf{b} \mathbf{1}^\top - \mathbf{W}_c \mathbf{Y} \big\|_F^2
    + \lambda \|\mathbf{W}\|_F^2,
    \label{eq:obj_stacked}
\end{equation}
where $\mathbf{W} \in \mathbb{R}^{d \times Kd'}$ 
and $\mathbf{b} \in \mathbb{R}^{d}$ are the weight and bias parameters,
$\mathbf{1} \in \mathbb{R}^{M}$ is the all-ones vector,
and $\lambda$ is the ridge regularization weight.

This objective is jointly convex in $\mathbf{W}$ and $\mathbf{b}$,
and admits a closed-form solution:
\begin{equation}
\begin{aligned}
    \mathbf{W} &= \mathbf{W}_c \tilde{\mathbf{Y}} \tilde{\mathbf{X}}^\top \big(\tilde{\mathbf{X}} \tilde{\mathbf{X}}^\top + \lambda \mathbf{I}\big)^{-1}, \\
    \mathbf{b} &= \mathbf{W}_c \boldsymbol{\mu}_y - \mathbf{W} \boldsymbol{\mu}_x,
\end{aligned}
\label{eq:sol}
\end{equation}
where $\boldsymbol{\mu}_x = \tfrac{1}{M}\sum_{t=1}^{M} \mathbf{x}_t$ and $\boldsymbol{\mu}_y = \tfrac{1}{M}\sum_{t=1}^{M} \mathbf{y}_t$ are the means over all $M$ calibration tokens.
The matrices $\tilde{\mathbf{X}}$ and $\tilde{\mathbf{Y}}$ subtract these means from each column of $\mathbf{X}$ and $\mathbf{Y}$.
The matrix $\tilde{\mathbf{X}} \tilde{\mathbf{X}}^\top + \lambda \mathbf{I}$ is symmetric positive definite for $\lambda > 0$.
Thus, we compute \eqref{eq:sol} efficiently using Cholesky factorization implemented in PyTorch's linear algebra module, 
without explicitly computing the matrix inverse.
We select $\lambda$ from $\{10^{-6}, 10^{-5}, \dots, 10^{0}\}$
by the lowest error on a held-out 20\% of the calibration set.
We study the effect of
$\lambda$ in Appendix~\ref{sec:lambda}.

At inference, the drafter reads the new target at layers $\ell'_1, \dots, \ell'_K$ 
and computes
\begin{equation}
    \mathbf{c}'_t = \mathrm{RMSNorm}\big(\mathbf{W}\,[{\mathbf{h}'}^{(\ell'_1)}_t; \dots; {\mathbf{h}'}^{(\ell'_K)}_t] + \mathbf{b}\big).
    \label{eq:ctx_new}
\end{equation}

These re-aligned context features enter the drafter's KV cache through \eqref{eq:kv} as before.
The projection $\mathbf{W}$ keeps the output dimension $d$ of $\mathbf{W}_c$.
Hence, the drafting cost stays nearly the same.
The drafter has learned to propose tokens 
from the context features of the source target during training.
DraftPort can be viewed as aligning representation spaces,
as the affine map $(\mathbf{W}, \mathbf{b})$ carries the new target's hidden states 
to the space the drafter was trained on.

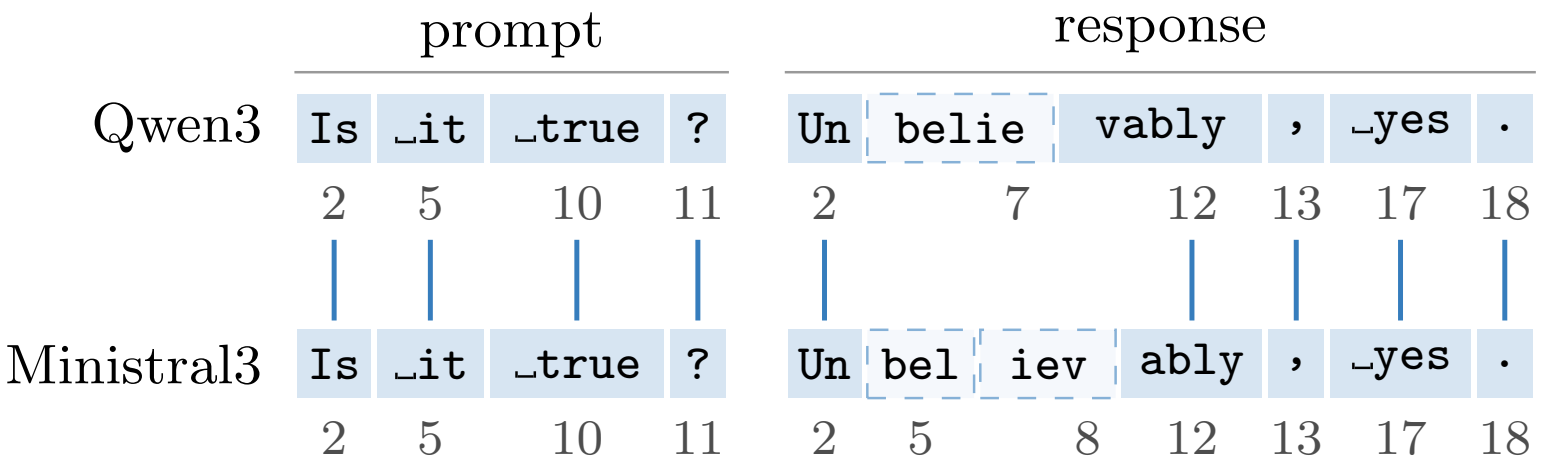
\begin{figure}[t]
\centering
\resizebox{0.65\linewidth}{!}{%
\begin{tikzpicture}[
  every node/.style={font=\footnotesize\ttfamily, inner sep=0pt, minimum height=11pt, anchor=center},
  ctok/.style={fill=figblue!20},
  unp/.style={fill=figblue!5, draw=figblue!60, dashed},
  pair/.style={figblue, thick},
  seglabel/.style={font=\small\rmfamily, minimum height=0pt},
  segbrace/.style={black!40},
  idx/.style={font=\footnotesize\rmfamily, text=black!70, minimum height=0pt},
  rowlabel/.style={font=\small\rmfamily, anchor=east, minimum height=0pt},
]
\node[rowlabel] at (-5pt,0.0pt) {Qwen3};
\node[rowlabel] at (-5pt,-38.0pt) {Ministral3};
\node[ctok, minimum width=11.80pt] at (6.40pt,0.0pt) {Is};
\node[idx] at (6.40pt,-12.0pt) {2};
\node[ctok, minimum width=17.20pt] at (21.90pt,0.0pt) {\textvisiblespace{}it};
\node[idx] at (21.90pt,-12.0pt) {5};
\node[ctok, minimum width=28.00pt] at (45.50pt,0.0pt) {\textvisiblespace{}true};
\node[idx] at (45.50pt,-12.0pt) {10};
\node[ctok, minimum width=9.00pt] at (65.00pt,0.0pt) {?};
\node[idx] at (65.00pt,-12.0pt) {11};
\node[ctok, minimum width=11.80pt] at (6.40pt,-38.0pt) {Is};
\node[idx] at (6.40pt,-50.0pt) {2};
\node[ctok, minimum width=17.20pt] at (21.90pt,-38.0pt) {\textvisiblespace{}it};
\node[idx] at (21.90pt,-50.0pt) {5};
\node[ctok, minimum width=28.00pt] at (45.50pt,-38.0pt) {\textvisiblespace{}true};
\node[idx] at (45.50pt,-50.0pt) {10};
\node[ctok, minimum width=9.00pt] at (65.00pt,-38.0pt) {?};
\node[idx] at (65.00pt,-50.0pt) {11};
\draw[pair] (6.40pt,-18pt) -- (6.40pt,-31pt);
\draw[pair] (21.90pt,-18pt) -- (21.90pt,-31pt);
\draw[pair] (45.50pt,-18pt) -- (45.50pt,-31pt);
\draw[pair] (65.00pt,-18pt) -- (65.00pt,-31pt);
\node[seglabel] at (35.00pt,15pt) {prompt};
\draw[segbrace] (0.00pt,9pt) -- (70.00pt,9pt);
\node[ctok, minimum width=11.80pt] at (85.40pt,0.0pt) {Un};
\node[idx] at (85.40pt,-12.0pt) {2};
\node[ctok, unp, minimum width=30.00pt] at (107.30pt,0.0pt) {belie};
\node[idx] at (116.40pt,-12.0pt) {7};
\node[ctok, minimum width=32.60pt] at (139.60pt,0.0pt) {vably};
\node[idx] at (144.60pt,-12.0pt) {12};
\node[ctok, minimum width=9.00pt] at (161.40pt,0.0pt) {,};
\node[idx] at (161.40pt,-12.0pt) {13};
\node[ctok, minimum width=22.60pt] at (178.20pt,0.0pt) {\textvisiblespace{}yes};
\node[idx] at (178.20pt,-12.0pt) {17};
\node[ctok, minimum width=9.00pt] at (195.00pt,0.0pt) {.};
\node[idx] at (195.00pt,-12.0pt) {18};
\node[ctok, minimum width=11.80pt] at (85.40pt,-38.0pt) {Un};
\node[idx] at (85.40pt,-50.0pt) {2};
\node[ctok, unp, minimum width=17.20pt] at (100.90pt,-38.0pt) {bel};
\node[idx] at (100.90pt,-50.0pt) {5};
\node[ctok, unp, minimum width=21.80pt] at (121.40pt,-38.0pt) {iev};
\node[idx] at (127.80pt,-50.0pt) {8};
\node[ctok, minimum width=22.60pt] at (144.60pt,-38.0pt) {ably};
\node[idx] at (144.60pt,-50.0pt) {12};
\node[ctok, minimum width=9.00pt] at (161.40pt,-38.0pt) {,};
\node[idx] at (161.40pt,-50.0pt) {13};
\node[ctok, minimum width=22.60pt] at (178.20pt,-38.0pt) {\textvisiblespace{}yes};
\node[idx] at (178.20pt,-50.0pt) {17};
\node[ctok, minimum width=9.00pt] at (195.00pt,-38.0pt) {.};
\node[idx] at (195.00pt,-50.0pt) {18};
\draw[pair] (85.40pt,-18pt) -- (85.40pt,-31pt);
\draw[pair] (144.60pt,-18pt) -- (144.60pt,-31pt);
\draw[pair] (161.40pt,-18pt) -- (161.40pt,-31pt);
\draw[pair] (178.20pt,-18pt) -- (178.20pt,-31pt);
\draw[pair] (195.00pt,-18pt) -- (195.00pt,-31pt);
\node[seglabel] at (139.50pt,15pt) {response};
\draw[segbrace] (79.00pt,9pt) -- (200.00pt,9pt);
\end{tikzpicture}}
\caption{A prompt-response sample tokenized by Qwen3 and Ministral3.
The number below each token is the index of its last character within the message.
Lines connect paired tokens, which share the same end index.
Dashed boxes are unpaired tokens.}
\label{fig:xtok}
\end{figure}

\subsection{Pairing Tokens across Different Tokenizers}
\label{sec:xtok}
The $(\mathbf{x}_t, \mathbf{y}_t)$ pairs require the two targets to read the same token at each position $t$.
This does not
hold when the new target uses a different tokenizer with the source target,
for example when it comes from a different model family.
Figure~\ref{fig:xtok} shows a prompt-response sample tokenized by Qwen3 and Ministral3.
Both tokenizers split the prompt ``\texttt{Is it true?}'' into the same four tokens.
In the response, however, Qwen3 splits ``\texttt{Unbelievably}'' into three tokens, while Ministral3 splits it into four.
After this word, the same position holds different tokens in the two sequences.
We therefore cannot pair the hidden states by position.

To address this problem,
DraftPort pairs the tokens of the two targets through the text they share.
We label each token by the index of its last character within its message.
For example, the token
``\texttt{Un}'' ends at the second character of the response in both sequences and is labeled 2.
Under causal attention, a token attends only to itself and the tokens on its left.
Two tokens with the same end index depend on the same prefix of the message.
Their hidden states should thus carry similar semantic information.
We therefore pair the source token and the new-target token that share the same end index.
A token whose end index has no match in the other sequence, such as Qwen3's ``\texttt{belie}'',
is left unpaired and not used.
We collect the hidden states of the paired tokens
and solve $\mathbf{W}$ and $\mathbf{b}$.

The source and new target 
also wrap the prompt and the response 
in their own chat template.
The template tokens differ between the two sequences.
We handle them separately and show in Appendix~\ref{sec:template} that they have a small effect on performance.

\subsection{Inference with Different Tokenizers}
\label{sec:xtok_infer}

At inference, decoding proceeds in rounds of drafting and verification.
In each round, 
the drafter conditions on the context features and the anchor token
to predict $B-1$ tokens $s_1, \dots, s_{B-1}$ in a single forward pass.
These tokens live in the 
vocabulary of the source tokenizer.
We convert them to text and re-tokenize the text with the target's tokenizer.
This gives $\gamma$ proposed tokens $u_1, \dots, u_\gamma$ in the target vocabulary for verification,
where $\gamma$ can differ from $B-1$.

The rejection sampling rule in \eqref{eq:accept} requires the drafter's probability $q_i(u_i)$ for each proposed token $u_i$.
With a shared tokenizer, $q_i$ is simply the drafter's predictive distribution at the $i$-th position.
When the tokenizers differ, the drafter predicts distributions over the source vocabulary.
It thus cannot provide $q_i(u_i)$ for $u_i$ which live in the target vocabulary.

In \eqref{eq:accept}, $q_i$ does not have to be the 
predictive distribution after drafter's output softmax.
Instead, $q_i(x)$ only needs to be the probability that
the drafting procedure
proposes token $x$ at the $i$-th position.
To construct a valid $q_i$ for the proposed token $u_i$,
we always use greedy decoding in the drafter.
It selects the token with the highest predicted probability at each position,
regardless of the target's sampling temperature $T$.
Given the preceding text, 
the drafted tokens and their re-tokenization are thus deterministic.
The resulting $q_i$ is a one-hot distribution over the target vocabulary,
with $q_i(u_i) = 1$ for the proposed token $u_i$ and $q_i(x) = 0$ for all other tokens $x \neq u_i$. 
Substituting it into \eqref{eq:accept}, 
the target accepts $u_i$ with probability $p_i(u_i)$.
If $u_i$ is rejected, 
the target re-samples the bonus token from $p_i(x) / (1 - p_i(u_i))$ for $x \neq u_i$.
As a result, each output token follows the target's distribution $p_i$ exactly,
under both greedy decoding ($T = 0$) and stochastic sampling ($T > 0$).
Overall, our speculative decoding remains lossless.

After verification, the drafter needs 
the context features of the accepted text and an anchor token
for the next round of drafting.
Both must be in the source vocabulary,
while the target produces hidden states at its own token positions 
and a bonus token from its own vocabulary.
We therefore 
use the source tokenizer
to re-tokenize the accepted text, including the bonus token.
We then pair the source and target tokens by their end indices as in Section~\ref{sec:xtok}.
Each paired source position takes the context feature 
computed from the target's hidden states by \eqref{eq:ctx_new}.
Unpaired source positions are dropped,
and the remaining positions are renumbered consecutively as the position indices in the drafter.
The last source token serves as the anchor of the next round.

\section{Experiments}
\subsection{Experimental Setup}

\paragraph{Evaluations.}
We evaluate our method in two settings.
In Section~\ref{sec:main_expt}, 
we consider real-world examples of target 
without released parallel drafters to assess the practical speedup of our method.
In Section~\ref{sec:main_expt_ref}, 
we focus on target 
with released DFlash drafters 
and use these drafters as references to assess 
how closely our adapted drafters
match their acceptance length and decoding speed.

\paragraph{Benchmarks.}
We evaluate our method on text and vision-language benchmarks.
The text benchmarks are GSM8K \cite{gsm8k}, MATH-500 \cite{math500}, AIME25 \cite{aime25}, HumanEval \cite{humaneval}, MBPP \cite{mbpp}, LiveCodeBench \cite{lcb}, and MT-Bench \cite{mt-bench}, covering mathematical reasoning, code generation, and chat.
The vision-language benchmarks are ChartQA \cite{chartqa}, MathVista \cite{mathvista}, and MM-MT-Bench \cite{pixtral}, covering chart understanding, visual mathematical reasoning, and multimodal chat.
We report average acceptance length and decoding speedup over autoregressive (AR) decoding.
We evaluate both greedy decoding ($T=0$) and stochastic sampling ($T=1$).
Greedy decoding always selects the token with the highest predictive probability, while stochastic sampling draws each token from the target's predictive distribution.

\paragraph{Implementation Details.}
We use 1024 samples from \texttt{Nemotron-Post-Training-Dataset-v2} \cite{nemotronnano2} as the calibration data.
This dataset is also used by DFlash \cite{dflash} for training the drafters.
Our adapted drafters keep the DFlash block size of 16.
Each block contains the last accepted token followed by 15 draft tokens.
Experiments are run on NVIDIA RTX A6000 GPUs.
We use Transformers \cite{hf-transformers} as the default decoding backend.
For Qwen3.5 and Qwen3.6,
we use SGLang \cite{sglang}
as the decoding backend
to support state rollback in their linear attention layers
during speculative decoding.

\begin{table}[t]
\centering
\caption{
Acceptance lengths and decoding speedups for Ministral-3-14B on text benchmarks
under greedy decoding ($T=0$) and stochastic sampling ($T=1$). 
Speedup is wall-clock speedup over autoregressive decoding.
Bold marks the highest speedup for each temperature.
GSM, MATH, AIME, HE, and MT denote GSM8K, MATH-500, AIME25, HumanEval, and MT-Bench.
}
\label{tab:ministral}
\renewcommand{\bhsize}{\small}
\setlength{\tabcolsep}{4.5pt}
\settowidth{\tauw}{11.62}\settowidth{\spw}{\textbf{6.65$\times$}}
\begin{adjustbox}{max width=\linewidth}
\begin{tabular}{ll*{8}{>{\centering\arraybackslash}p{\tauw}}*{8}{>{\centering\arraybackslash}p{\spw}}}
\toprule
Method & Drafter & \multicolumn{8}{c}{Acceptance length} & \multicolumn{8}{c}{Speedup} \\
\cmidrule(lr){3-10}\cmidrule(lr){11-18}
 & & \bh{GSM} & \bh{MATH} & \bh{AIME} & \bh{HE} & \bh{MBPP} & \bh{LCB} & \bh{MT} & \bh{Avg.} & \bh{GSM} & \bh{MATH} & \bh{AIME} & \bh{HE} & \bh{MBPP} & \bh{LCB} & \bh{MT} & \bh{Avg.} \\
\midrule
\multicolumn{18}{l}{Temperature = 0} \\
\midrule
SD & Ministral-3-3B & 4.63 & 4.52 & 4.31 & 4.29 & 4.30 & 4.10 & 3.46 & 4.23 & 1.53$\times$ & 1.44$\times$ & 1.38$\times$ & 1.37$\times$ & 1.38$\times$ & 1.39$\times$ & 1.19$\times$ & 1.38$\times$ \\
\cmidrule(l){1-18}
Token & Qwen3-0.6B & 3.43 & 3.30 & 3.09 & 3.32 & 3.04 & 3.30 & 2.60 & 3.15 & 1.06$\times$ & 0.98$\times$ & 0.91$\times$ & 1.00$\times$ & 0.94$\times$ & 0.97$\times$ & 0.81$\times$ & 0.95$\times$ \\
Timing & Llama-3.2-1B & 3.33 & 3.20 & 2.98 & 2.93 & 3.17 & 2.79 & 2.59 & 3.00 & 1.55$\times$ & 1.46$\times$ & 1.39$\times$ & 1.41$\times$ & 1.48$\times$ & 1.34$\times$ & 1.23$\times$ & 1.41$\times$ \\
& SDAR-1.7B-b16 & 4.42 & 4.24 & 3.75 & 3.38 & 3.77 & 3.31 & 3.01 & 3.70 & 2.53$\times$ & 2.40$\times$ & 2.07$\times$ & 1.92$\times$ & 2.16$\times$ & 1.81$\times$ & 1.45$\times$ & 2.05$\times$ \\
\cmidrule(l){1-18}
TLI & Qwen3-0.6B & 3.13 & 3.12 & 3.04 & 3.22 & 2.92 & 3.19 & 2.49 & 3.02 & 0.94$\times$ & 0.94$\times$ & 0.93$\times$ & 0.97$\times$ & 0.91$\times$ & 0.95$\times$ & 0.76$\times$ & 0.91$\times$ \\
& Llama-3.2-1B & 2.71 & 2.80 & 2.71 & 2.81 & 2.96 & 2.70 & 2.40 & 2.73 & 1.26$\times$ & 1.30$\times$ & 1.27$\times$ & 1.30$\times$ & 1.40$\times$ & 1.21$\times$ & 1.14$\times$ & 1.27$\times$ \\
& SDAR-1.7B-b16 & 3.71 & 3.79 & 3.58 & 3.32 & 3.53 & 3.24 & 2.80 & 3.42 & 2.25$\times$ & 2.22$\times$ & 2.03$\times$ & 1.93$\times$ & 2.09$\times$ & 1.84$\times$ & 1.45$\times$ & 1.97$\times$ \\
\cmidrule(l){1-18}
Omni & Qwen3-0.6B & 2.78 & 2.74 & 2.63 & 2.68 & 2.64 & 2.62 & 2.19 & 2.61 & 0.83$\times$ & 0.80$\times$ & 0.75$\times$ & 0.77$\times$ & 0.74$\times$ & 0.74$\times$ & 0.60$\times$ & 0.75$\times$ \\
Draft & Llama-3.2-1B & 2.12 & 2.15 & 2.05 & 2.21 & 2.11 & 2.12 & 1.91 & 2.10 & 0.90$\times$ & 0.90$\times$ & 0.81$\times$ & 0.93$\times$ & 0.85$\times$ & 0.88$\times$ & 0.80$\times$ & 0.87$\times$ \\
& SDAR-1.7B-b16 & 3.85 & 4.00 & 3.58 & 3.34 & 3.44 & 3.19 & 2.76 & 3.45 & 2.26$\times$ & 2.27$\times$ & 1.96$\times$ & 1.94$\times$ & 2.01$\times$ & 1.79$\times$ & 1.40$\times$ & 1.95$\times$ \\
\cmidrule(l){1-18}
Ours & Qwen3-4B-DFlash & 3.62 & 3.41 & 3.23 & 3.66 & 4.17 & 3.56 & 2.73 & 3.48 & 2.87$\times$ & 2.55$\times$ & \textbf{2.32$\times$} & \textbf{2.80$\times$} & \textbf{3.23$\times$} & \textbf{2.60$\times$} & 1.81$\times$ & \textbf{2.60$\times$} \\
& Qwen3-4B-DSpark & 4.01 & 3.32 & 3.09 & 3.70 & 4.14 & 3.35 & 2.83 & 3.49 & 3.04$\times$ & 2.39$\times$ & 2.15$\times$ & 2.74$\times$ & 3.12$\times$ & 2.37$\times$ & \textbf{1.87$\times$} & 2.53$\times$ \\
& Qwen3-4B-DFlash2 & 4.39 & 3.69 & 3.45 & 3.84 & 4.09 & 3.56 & 2.90 & 3.70 & \textbf{3.16$\times$} & \textbf{2.56$\times$} & 2.31$\times$ & 2.74$\times$ & 2.96$\times$ & 2.45$\times$ & 1.78$\times$ & 2.57$\times$ \\
\midrule
\multicolumn{18}{l}{Temperature = 1} \\
\midrule
SD & Ministral-3-3B & 4.51 & 4.32 & 4.03 & 3.94 & 3.97 & 3.57 & 3.06 & 3.91 & 1.53$\times$ & 1.48$\times$ & 1.40$\times$ & 1.35$\times$ & 1.43$\times$ & 1.26$\times$ & 1.17$\times$ & 1.37$\times$ \\
\cmidrule(l){1-18}
Token & Qwen3-0.6B & 3.20 & 2.99 & 2.67 & 2.82 & 2.57 & 2.52 & 2.09 & 2.69 & 1.03$\times$ & 0.95$\times$ & 0.90$\times$ & 0.96$\times$ & 0.89$\times$ & 0.86$\times$ & 0.74$\times$ & 0.90$\times$ \\
Timing & Llama-3.2-1B & 2.98 & 2.75 & 2.41 & 2.44 & 2.62 & 2.08 & 2.02 & 2.47 & 1.49$\times$ & 1.38$\times$ & 1.23$\times$ & 1.26$\times$ & 1.35$\times$ & 1.11$\times$ & 1.03$\times$ & 1.26$\times$ \\
& SDAR-1.7B-b16 & 3.60 & 3.32 & 2.80 & 2.51 & 2.79 & 2.17 & 2.22 & 2.77 & 2.05$\times$ & 1.86$\times$ & 1.49$\times$ & 1.40$\times$ & 1.60$\times$ & 1.19$\times$ & 1.03$\times$ & 1.52$\times$ \\
\cmidrule(l){1-18}
TLI & Qwen3-0.6B & 2.98 & 2.97 & 2.84 & 2.92 & 2.67 & 2.77 & 2.24 & 2.77 & 0.97$\times$ & 0.95$\times$ & 0.94$\times$ & 1.01$\times$ & 0.93$\times$ & 0.95$\times$ & 0.82$\times$ & 0.94$\times$ \\
& Llama-3.2-1B & 2.48 & 2.53 & 2.36 & 2.50 & 2.65 & 2.25 & 2.09 & 2.41 & 1.23$\times$ & 1.23$\times$ & 1.20$\times$ & 1.26$\times$ & 1.35$\times$ & 1.16$\times$ & 1.06$\times$ & 1.21$\times$ \\
& SDAR-1.7B-b16 & 3.26 & 3.17 & 2.88 & 2.66 & 2.93 & 2.45 & 2.40 & 2.82 & 1.92$\times$ & 1.86$\times$ & 1.59$\times$ & 1.56$\times$ & 1.75$\times$ & 1.42$\times$ & 1.26$\times$ & 1.62$\times$ \\
\cmidrule(l){1-18}
Omni & Qwen3-0.6B & 2.74 & 2.70 & 2.62 & 2.62 & 2.57 & 2.43 & 2.10 & 2.54 & 0.79$\times$ & 0.78$\times$ & 0.73$\times$ & 0.75$\times$ & 0.74$\times$ & 0.69$\times$ & 0.58$\times$ & 0.72$\times$ \\
Draft & Llama-3.2-1B & 2.09 & 2.10 & 2.08 & 2.10 & 2.06 & 1.92 & 1.79 & 2.02 & 0.88$\times$ & 0.85$\times$ & 0.84$\times$ & 0.89$\times$ & 0.83$\times$ & 0.81$\times$ & 0.73$\times$ & 0.83$\times$ \\
& SDAR-1.7B-b16 & 3.77 & 3.84 & 3.45 & 3.10 & 3.18 & 2.79 & 2.47 & 3.23 & 2.20$\times$ & 2.18$\times$ & 1.89$\times$ & 1.78$\times$ & 1.82$\times$ & 1.55$\times$ & 1.27$\times$ & 1.81$\times$ \\
\cmidrule(l){1-18}
Ours & Qwen3-4B-DFlash & 3.59 & 3.26 & 3.06 & 3.34 & 3.75 & 2.89 & 2.42 & 3.19 & 2.78$\times$ & 2.41$\times$ & \textbf{2.16$\times$} & \textbf{2.51$\times$} & \textbf{2.85$\times$} & \textbf{2.05$\times$} & 1.54$\times$ & \textbf{2.33$\times$} \\
& Qwen3-4B-DSpark & 3.92 & 3.16 & 2.86 & 3.36 & 3.74 & 2.87 & 2.43 & 3.19 & 2.93$\times$ & 2.29$\times$ & 1.97$\times$ & 2.44$\times$ & 2.78$\times$ & 1.94$\times$ & \textbf{1.55$\times$} & 2.27$\times$ \\
& Qwen3-4B-DFlash2 & 4.31 & 3.56 & 3.22 & 3.56 & 3.68 & 2.98 & 2.51 & 3.40 & \textbf{3.13$\times$} & \textbf{2.46$\times$} & 2.12$\times$ & 2.50$\times$ & 2.65$\times$ & 1.97$\times$ & 1.50$\times$ & \textbf{2.33$\times$} \\
\bottomrule
\end{tabular}
\end{adjustbox}
\end{table}

\subsection{Target without Released DFlash Drafters}
\label{sec:main_expt}
In this experiment, we evaluate our method on Ministral-3-14B-Instruct-2512 \cite{ministral3},
a 14B vision-language model.
Since no parallel drafter has been released for this model,
it provides a practical setting for evaluating our method.

Our method adapts Qwen3-4B-DFlash,
which is a DFlash drafter 
originally trained for Qwen3-4B.
This drafter uses the tokenizer of Qwen3-4B,
which is different from that of Ministral-3-14B.
We also adapt two DFlash variants,
Qwen3-4B-DSpark \cite{dspark} and Qwen3-4B-DFlash2 \cite{dflash2},
to show that our method applies beyond the original DFlash.

We compare with baselines that do not require drafter training from scratch,
which are thus suitable for rapid deployment on new target models.
These include standard speculative decoding (SD), 
which uses a smaller standalone LM from the same family to serve as the drafter.
We use Ministral-3-3B, the smallest model in the Ministral-3 family.
We also compare against three cross-tokenizer methods, 
TokenTiming \cite{tokentiming}, TLI \cite{tli}, and OmniDraft \cite{omnidraft}.
These methods allow smaller LMs from other families to serve as drafters.
We evaluate each method with two AR drafters: Qwen3-0.6B \cite{qwen3} and Llama-3.2-1B-Instruct \cite{llama32}, 
and one Diffusion LM (DLM) drafter: SDAR-1.7B-b16 \cite{sdar}.
DLM drafter is a standalone model that generates multiple tokens in parallel,
while AR drafters generate one token per forward pass.
All AR drafters use a draft length of 4, and the DLM drafter uses a block size of 16.

Table \ref{tab:ministral} shows the acceptance lengths and wall-clock decoding speedups on Ministral-3-14B.
Our adapted drafters achieve the highest wall-clock speedup on every benchmark under both temperatures.
With Qwen3-4B-DFlash, our method achieves an average speedup of $2.60\times$ under greedy decoding,
outperforming the strongest baseline, TokenTiming with SDAR-1.7B, by 26.8\%.
Under stochastic sampling, it achieves $2.33\times$,
outperforming the strongest baseline, OmniDraft with SDAR-1.7B, by 28.7\%.
The adapted DSpark and DFlash2 also outperform all baselines in average speedup under both temperatures.
Among all baselines, 
SDAR-1.7B achieves the highest average speedups under both temperatures.

Notably,
a longer acceptance length does not always lead to a higher speedup.
SD with Ministral-3-3B achieves the longest acceptance length 
under both temperatures,
yet its average speedup under greedy decoding is only 1.38$\times$.
Similarly, Llama-3.2-1B achieves higher speedups than Qwen3-0.6B despite shorter acceptance lengths.
Conversely, our method achieves the highest speedups
with average acceptance lengths comparable to those of the SDAR baselines.

\begin{figure}[t]
    \centering
    \includegraphics[width=0.48\linewidth]{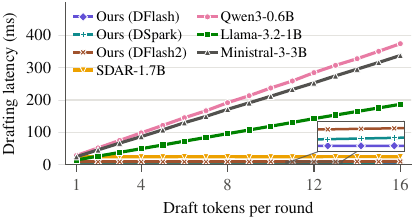}
    \caption{
        Drafting latency versus the number of draft tokens per round.
    }
    \label{fig:draft_latency}
\end{figure}

To explain these results, we measure the drafting latency of each drafter
versus the number of draft tokens per round in Figure~\ref{fig:draft_latency}.
The latency of AR drafters grows linearly with the number of draft tokens.
At the draft length of 4, Ministral-3-3B and Qwen3-0.6B take about 87 ms and 98 ms,
while Llama-3.2-1B takes about 50 ms.
In contrast, parallel drafters keep a nearly constant latency.
SDAR-1.7B takes about 25 ms per round, 
and our adapted DFlash drafter takes only about 5.8 ms.
The adapted DSpark and DFlash2 take about 7.8 ms and 9.7 ms,
slightly more than DFlash because of their additional modules.
Unlike SDAR-1.7B, which has 28 layers,
the DFlash-series drafters are lightweight 5-layer transformers designed specifically for drafting.
They leverage the target's hidden states as context, 
allowing a much shallower model to produce draft tokens efficiently.
These comparisons highlight the importance of 
drafting efficiency for end-to-end speedup.

\paragraph{Vision-Language Benchmarks.}
Ministral-3-14B contains a vision encoder alongside the language backbone.
This enables it to process query with images and answer in text.
We evaluate whether our adapted drafter can also accelerate generation under image-text queries.
We use the same $(\mathbf{W}, \mathbf{b})$ learned on text-only calibration data.
At inference, we apply this mapping to the target's hidden states 
at both image and text token 
positions to construct the context features for all positions.

\begin{table}[t]
\centering
\caption{
Acceptance lengths and decoding speedups for Ministral-3-14B on vision-language benchmarks
under greedy decoding ($T=0$) and stochastic sampling ($T=1$).
Bold marks the highest speedup for each temperature.
CQA, MV, and MMT denote ChartQA, MathVista, and MM-MT-Bench.
}
\label{tab:ministral-vlm}
\footnotesize
\setlength{\tabcolsep}{3.5pt}
\settowidth{\tauw}{MMT}\settowidth{\spw}{\textbf{2.07$\times$}}
\begin{adjustbox}{max width=\linewidth}
\begin{tabular}{ll*{4}{>{\centering\arraybackslash}p{\tauw}}*{4}{>{\centering\arraybackslash}p{\spw}}}
\toprule
Method & Drafter & \multicolumn{4}{c}{Acceptance length} & \multicolumn{4}{c}{Speedup} \\
\cmidrule(lr){3-6}\cmidrule(lr){7-10}
 & & \bh{CQA} & \bh{MV} & \bh{MMT} & \bh{Avg.} & \bh{CQA} & \bh{MV} & \bh{MMT} & \bh{Avg.} \\
\midrule
\multicolumn{10}{l}{Temperature = 0} \\
\midrule
SD & Ministral-3-3B & 3.69 & 3.26 & 3.33 & 3.43 & 1.29$\times$ & 1.20$\times$ & 1.13$\times$ & 1.20$\times$ \\
\cmidrule(l){1-10}
Token & Llama-3.2-1B & 2.46 & 2.42 & 2.46 & 2.45 & 1.19$\times$ & 1.18$\times$ & 1.14$\times$ & 1.17$\times$ \\
Timing & SDAR-1.7B-b16 & 2.85 & 2.75 & 2.75 & 2.78 & 1.58$\times$ & 1.49$\times$ & 1.41$\times$ & 1.49$\times$ \\
& InternVL3.5-1B & 3.14 & 2.75 & 3.05 & 2.98 & 0.93$\times$ & 0.84$\times$ & 0.90$\times$ & 0.89$\times$ \\
\cmidrule(l){1-10}
TLI & Llama-3.2-1B & 2.20 & 2.30 & 2.28 & 2.26 & 1.14$\times$ & 1.15$\times$ & 1.10$\times$ & 1.13$\times$ \\
& SDAR-1.7B-b16 & 2.83 & 2.69 & 2.61 & 2.71 & 1.61$\times$ & 1.50$\times$ & 1.37$\times$ & 1.49$\times$ \\
& InternVL3.5-1B & 3.07 & 2.71 & 2.92 & 2.90 & 0.87$\times$ & 0.82$\times$ & 0.87$\times$ & 0.85$\times$ \\
\cmidrule(l){1-10}
Omni & Llama-3.2-1B & 1.83 & 1.85 & 1.85 & 1.84 & 0.78$\times$ & 0.79$\times$ & 0.74$\times$ & 0.77$\times$ \\
Draft & SDAR-1.7B-b16 & 2.76 & 2.65 & 2.58 & 2.66 & 1.54$\times$ & 1.49$\times$ & 1.36$\times$ & 1.46$\times$ \\
& InternVL3.5-1B & 2.85 & 2.44 & 2.52 & 2.60 & 0.80$\times$ & 0.66$\times$ & 0.72$\times$ & 0.72$\times$ \\
\cmidrule(l){1-10}
Ours & Qwen3-4B-DFlash & 3.14 & 2.67 & 2.88 & 2.90 & 2.31$\times$ & 1.97$\times$ & 1.94$\times$ & 2.07$\times$ \\
& Qwen3-4B-DSpark & 3.34 & 2.74 & 3.02 & 3.03 & 2.40$\times$ & 1.97$\times$ & 1.93$\times$ & 2.10$\times$ \\
& Qwen3-4B-DFlash2 & 3.71 & 2.97 & 3.19 & 3.29 & \textbf{2.53$\times$} & \textbf{2.02$\times$} & \textbf{1.97$\times$} & \textbf{2.18$\times$} \\
\midrule
\multicolumn{10}{l}{Temperature = 1} \\
\midrule
SD & Ministral-3-3B & 3.05 & 2.66 & 2.83 & 2.85 & 1.19$\times$ & 1.12$\times$ & 1.10$\times$ & 1.14$\times$ \\
\cmidrule(l){1-10}
Token & Llama-3.2-1B & 1.78 & 1.73 & 1.75 & 1.75 & 0.97$\times$ & 0.92$\times$ & 0.91$\times$ & 0.93$\times$ \\
Timing & SDAR-1.7B-b16 & 1.89 & 1.89 & 1.86 & 1.88 & 1.00$\times$ & 1.00$\times$ & 0.94$\times$ & 0.98$\times$ \\
& InternVL3.5-1B & 2.22 & 2.00 & 2.07 & 2.10 & 0.78$\times$ & 0.70$\times$ & 0.73$\times$ & 0.74$\times$ \\
\cmidrule(l){1-10}
TLI & Llama-3.2-1B & 1.82 & 1.96 & 1.92 & 1.90 & 1.01$\times$ & 1.09$\times$ & 1.03$\times$ & 1.04$\times$ \\
& SDAR-1.7B-b16 & 2.13 & 2.20 & 2.12 & 2.15 & 1.20$\times$ & 1.19$\times$ & 1.11$\times$ & 1.17$\times$ \\
& InternVL3.5-1B & 2.47 & 2.28 & 2.39 & 2.38 & 0.87$\times$ & 0.84$\times$ & 0.85$\times$ & 0.85$\times$ \\
\cmidrule(l){1-10}
Omni & Llama-3.2-1B & 1.65 & 1.72 & 1.69 & 1.69 & 0.69$\times$ & 0.71$\times$ & 0.69$\times$ & 0.70$\times$ \\
Draft & SDAR-1.7B-b16 & 2.22 & 2.24 & 2.11 & 2.19 & 1.22$\times$ & 1.23$\times$ & 1.10$\times$ & 1.18$\times$ \\
& InternVL3.5-1B & 2.31 & 2.12 & 2.11 & 2.18 & 0.74$\times$ & 0.66$\times$ & 0.69$\times$ & 0.70$\times$ \\
\cmidrule(l){1-10}
Ours & Qwen3-4B-DFlash & 2.43 & 2.14 & 2.10 & 2.22 & 1.71$\times$ & \textbf{1.56$\times$} & 1.40$\times$ & \textbf{1.55$\times$} \\
& Qwen3-4B-DSpark & 2.55 & 2.21 & 2.16 & 2.31 & 1.65$\times$ & 1.54$\times$ & 1.36$\times$ & 1.52$\times$ \\
& Qwen3-4B-DFlash2 & 2.67 & 2.23 & 2.37 & 2.42 & \textbf{1.73$\times$} & 1.46$\times$ & \textbf{1.42$\times$} & 1.54$\times$ \\
\bottomrule
\end{tabular}
\end{adjustbox}
\end{table}

For the cross-tokenizer baselines, we use Llama-3.2-1B as the AR drafter, 
as it outperforms Qwen3-0.6B on text benchmarks, 
and SDAR-1.7B-b16 as the DLM drafter.
Since both are text-only models and ignore image inputs,
we additionally include InternVL3.5-1B \cite{internvl35} as a vision-language AR drafter.
InternVL3.5-1B uses Qwen3-0.6B as its language model backbone.

Table \ref{tab:ministral-vlm} shows the acceptance length and decoding speedup 
on Ministral-3-14B.
All methods achieve lower acceptance lengths and speedups on vision-language benchmarks than on text benchmarks. 
Yet, our adapted drafters achieve the highest average speedups among all methods.
Under greedy decoding, Qwen3-4B-DFlash2 reaches $2.18\times$,
and under stochastic sampling, Qwen3-4B-DFlash reaches $1.55\times$.
Among the baselines, 
SDAR-1.7B again achieves the highest average speedups.
Using InternVL3.5-1B as the drafter improves the acceptance lengths of all cross-tokenizer baselines over Llama-3.2-1B, 
but reduces their speedups due to higher drafting costs. 
This is consistent with prior findings that 
processing visual information in the drafter may offer limited benefits relative to its overhead \cite{gagrani2024speculative,xie2026hivis}.

\subsection{Target with Released DFlash Drafters}
\label{sec:main_expt_ref}
In this section,
we evaluate our method on 
target
with released DFlash drafters.
These drafters serve as references to assess 
how closely our adaptation 
matches the performance of a drafter trained specifically for each target.
We evaluate Qwen3-8B \cite{qwen3}, Qwen3.5-9B \cite{qwen35}, 
and Qwen3.6-27B \cite{qwen36}, 
spanning different model versions and sizes 
as the new targets.
In each experiment, 
the adapted drafter uses the same tokenizer as the new target,
which removes the additional challenge of tokenizer mismatch.

\begin{table}[t]
\centering
\caption{
Acceptance lengths and decoding speedups for Qwen targets with released DFlash drafters on text benchmarks
under greedy decoding ($T=0$) and stochastic sampling ($T=1$).
For each target, the first row is its released DFlash drafter, which serves as the \refcell{reference}.
The remaining rows are DFlash drafters released for other models, adapted to the target with our method.
Speedup is wall-clock speedup over autoregressive decoding.
GSM, MATH, AIME, HE, and MT denote GSM8K, MATH-500, AIME25, HumanEval, and MT-Bench.
}
\label{tab:released}
\renewcommand{\bhsize}{\small}
\setlength{\tabcolsep}{4.5pt}
\settowidth{\tauw}{11.62}\settowidth{\spw}{6.65$\times$}
\begin{adjustbox}{max width=\linewidth}
\begin{tabular}{ll*{8}{>{\centering\arraybackslash}p{\tauw}}*{8}{>{\centering\arraybackslash}p{\spw}}}
\toprule
Target & Drafter & \multicolumn{8}{c}{Acceptance length} & \multicolumn{8}{c}{Speedup} \\
\cmidrule(lr){3-10}\cmidrule(lr){11-18}
 & & \bh{GSM} & \bh{MATH} & \bh{AIME} & \bh{HE} & \bh{MBPP} & \bh{LCB} & \bh{MT} & \bh{Avg.} & \bh{GSM} & \bh{MATH} & \bh{AIME} & \bh{HE} & \bh{MBPP} & \bh{LCB} & \bh{MT} & \bh{Avg.} \\
\midrule
\multicolumn{18}{l}{Temperature = 0} \\
\midrule
Qwen3-8B & \refcell{Qwen3-8B-DFlash} & \refcell{6.46} & \refcell{8.22} & \refcell{7.32} & \refcell{6.45} & \refcell{5.92} & \refcell{5.99} & \refcell{4.22} & \refcell{6.37} & \refcell{4.90$\times$} & \refcell{6.04$\times$} & \refcell{5.13$\times$} & \refcell{4.90$\times$} & \refcell{4.43$\times$} & \refcell{4.45$\times$} & \refcell{2.63$\times$} & \refcell{4.64$\times$} \\
 & Qwen3-4B-DFlash & 6.07 & 7.80 & 7.07 & 6.08 & 5.40 & 5.67 & 3.94 & 6.00 & 4.44$\times$ & 5.84$\times$ & 5.06$\times$ & 4.87$\times$ & 4.25$\times$ & 4.38$\times$ & 2.60$\times$ & 4.49$\times$ \\
\cmidrule(l){1-18}
Qwen3.5-9B & \refcell{Qwen3.5-9B-DFlash} & \refcell{8.02} & \refcell{8.43} & \refcell{7.44} & \refcell{9.95} & \refcell{6.64} & \refcell{5.76} & \refcell{4.94} & \refcell{7.31} & \refcell{5.04$\times$} & \refcell{5.43$\times$} & \refcell{4.96$\times$} & \refcell{5.61$\times$} & \refcell{4.23$\times$} & \refcell{3.57$\times$} & \refcell{2.58$\times$} & \refcell{4.49$\times$} \\
 & Qwen3.5-4B-DFlash & 7.37 & 7.79 & 6.64 & 9.15 & 5.86 & 5.33 & 4.62 & 6.68 & 4.97$\times$ & 5.51$\times$ & 4.77$\times$ & 5.50$\times$ & 4.07$\times$ & 3.62$\times$ & 2.58$\times$ & 4.43$\times$ \\
\cmidrule(l){1-18}
Qwen3.6-27B & \refcell{Qwen3.6-27B-DFlash} & \refcell{7.33} & \refcell{7.86} & \refcell{6.71} & \refcell{11.62} & \refcell{7.64} & \refcell{5.66} & \refcell{4.89} & \refcell{7.39} & \refcell{4.93$\times$} & \refcell{5.45$\times$} & \refcell{4.66$\times$} & \refcell{6.65$\times$} & \refcell{4.65$\times$} & \refcell{3.48$\times$} & \refcell{2.69$\times$} & \refcell{4.64$\times$} \\
 & Qwen3.5-4B-DFlash & 7.21 & 7.62 & 6.45 & 10.25 & 6.31 & 5.12 & 4.53 & 6.78 & 4.97$\times$ & 5.45$\times$ & 4.75$\times$ & 6.20$\times$ & 4.17$\times$ & 3.35$\times$ & 2.54$\times$ & 4.49$\times$ \\
 & Qwen3.5-9B-DFlash & 7.55 & 7.93 & 6.89 & 10.74 & 6.51 & 5.37 & 4.76 & 7.11 & 5.10$\times$ & 5.54$\times$ & 4.89$\times$ & 6.18$\times$ & 4.18$\times$ & 3.36$\times$ & 2.56$\times$ & 4.54$\times$ \\
\midrule
\multicolumn{18}{l}{Temperature = 1} \\
\midrule
Qwen3-8B & \refcell{Qwen3-8B-DFlash} & \refcell{5.47} & \refcell{6.37} & \refcell{4.80} & \refcell{5.25} & \refcell{4.86} & \refcell{4.50} & \refcell{3.50} & \refcell{4.96} & \refcell{4.02$\times$} & \refcell{4.50$\times$} & \refcell{3.15$\times$} & \refcell{3.76$\times$} & \refcell{3.50$\times$} & \refcell{3.17$\times$} & \refcell{2.12$\times$} & \refcell{3.46$\times$} \\
 & Qwen3-4B-DFlash & 5.40 & 6.30 & 4.66 & 5.07 & 4.61 & 4.46 & 3.40 & 4.84 & 3.71$\times$ & 4.44$\times$ & 3.14$\times$ & 3.51$\times$ & 3.13$\times$ & 3.10$\times$ & 2.08$\times$ & 3.30$\times$ \\
\cmidrule(l){1-18}
Qwen3.5-9B & \refcell{Qwen3.5-9B-DFlash} & \refcell{7.28} & \refcell{7.55} & \refcell{6.46} & \refcell{8.49} & \refcell{5.58} & \refcell{4.67} & \refcell{4.29} & \refcell{6.33} & \refcell{4.27$\times$} & \refcell{4.67$\times$} & \refcell{4.23$\times$} & \refcell{4.47$\times$} & \refcell{3.45$\times$} & \refcell{2.76$\times$} & \refcell{2.21$\times$} & \refcell{3.72$\times$} \\
 & Qwen3.5-4B-DFlash & 6.92 & 7.08 & 5.88 & 7.98 & 5.21 & 4.30 & 4.11 & 5.93 & 4.45$\times$ & 4.74$\times$ & 4.16$\times$ & 4.40$\times$ & 3.59$\times$ & 2.85$\times$ & 2.25$\times$ & 3.78$\times$ \\
\cmidrule(l){1-18}
Qwen3.6-27B & \refcell{Qwen3.6-27B-DFlash} & \refcell{7.11} & \refcell{7.35} & \refcell{6.18} & \refcell{11.32} & \refcell{7.08} & \refcell{5.05} & \refcell{4.50} & \refcell{6.94} & \refcell{4.76$\times$} & \refcell{5.01$\times$} & \refcell{4.27$\times$} & \refcell{6.12$\times$} & \refcell{4.25$\times$} & \refcell{2.98$\times$} & \refcell{2.37$\times$} & \refcell{4.25$\times$} \\
 & Qwen3.5-4B-DFlash & 7.02 & 7.23 & 6.07 & 10.13 & 6.00 & 4.70 & 4.24 & 6.48 & 4.83$\times$ & 5.03$\times$ & 4.38$\times$ & 6.08$\times$ & 3.94$\times$ & 2.92$\times$ & 2.31$\times$ & 4.21$\times$ \\
 & Qwen3.5-9B-DFlash & 7.34 & 7.61 & 6.44 & 10.64 & 6.26 & 4.89 & 4.41 & 6.80 & 4.84$\times$ & 5.27$\times$ & 4.45$\times$ & 6.14$\times$ & 3.93$\times$ & 2.90$\times$ & 2.33$\times$ & 4.27$\times$ \\
\bottomrule
\end{tabular}
\end{adjustbox}
\end{table}

Table \ref{tab:released} compares the acceptance lengths 
and decoding speedups of our adapted drafters with those of the released DFlash references.
On all targets and both temperatures, our method retains $91$--$98\%$ of the reference average acceptance length and $95$--$102\%$ of the reference average speedup.
Notably, under stochastic sampling,
adapting Qwen3.5-4B-DFlash to Qwen3.5-9B and Qwen3.5-9B-DFlash to Qwen3.6-27B
slightly exceeds the reference speedup by 1.6\% and 0.5\%, respectively,
despite shorter acceptance lengths.
This is because both adapted drafters are smaller than the references and have lower drafting costs.

On Qwen3.6-27B, the adapted Qwen3.5-4B-DFlash and Qwen3.5-9B-DFlash retain $97$--$101\%$ of the reference speedup.
Our method thus remains effective when adapting across both model sizes and Qwen versions.
These results suggest that a simple affine map can effectively align the hidden states of a new target
with the space the drafter was trained on.
Results on the vision-language benchmarks 
for these targets (and similar trends) are provided in Appendix~\ref{sec:released_vlm}.

\begin{figure}[!ht]
    \centering
    \includegraphics[width=0.6\linewidth]{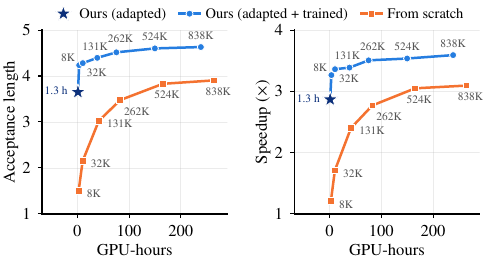}
    \caption{
        Acceptance length (Left) and speedup (Right) versus training compute on Ministral-3-14B.
        Compute is measured in RTX A6000 GPU-hours.
        The star marks our adapted drafter, which takes 1.3 GPU-hours.
        Labels show the number of training samples seen at each checkpoint.
    }
    \label{fig:frontier}
\end{figure}

\subsection{Comparison with Training from Scratch}
\label{sec:frontier}
The standard way to support a new target is to train a new DFlash drafter from scratch.
This leaves the drafters already trained for other targets unused.
DraftPort instead reuses the existing trained drafters.
In this experiment, we compare the performance that DraftPort and training from scratch
reach under the same compute.
We use Ministral-3-14B as the target.
Our method first adapts Qwen3-4B-DFlash as in Section~\ref{sec:main_expt}.
We then continue to train the adapted drafter with the original DFlash objective \cite{dflash}.
This objective assumes that the drafter and the target share the same tokenizer.
However, our drafter uses the tokenizer of Qwen3-4B.
We therefore re-tokenize the training responses with this tokenizer to obtain the labels.
We also pair the tokens by their end indices as in Section~\ref{sec:xtok} to obtain the context features.
The baseline trains the drafter from random initialization.
It uses the native tokenizer of Ministral-3-14B and thus avoids this tokenizer mismatch.
We use the SpecForge framework \cite{specforge} to train both drafters on the same 838K samples
of \texttt{Nemotron-Post-Training-Dataset-v2} \cite{nemotronnano2}.
Due to limited computational resources, we train for one epoch.
Appendix~\ref{app:frontier} provides the training details and the 
detailed adaptation cost of DraftPort.

Figure~\ref{fig:frontier} plots the average acceptance length and decoding speedup
on GSM8K and HumanEval against the compute in GPU-hours.
The compute of our method includes the 75.7 GPU-minutes of adaptation.
Our adapted drafter reaches a speedup of $2.87\times$ without any training.
Training from scratch requires about 110 GPU-hours to reach the same speedup.
This is about $87\times$ the compute of our adaptation.

The adapted drafter also 
acts as an effective initialization for further training.
Its speedup improves rapidly in the early stage of training.
After training on only 8K samples, 
it reaches $3.27\times$ at a total of 3.6 GPU-hours.
This already exceeds the $3.09\times$ of training from scratch for the full epoch,
which takes 264 GPU-hours.
Our method 
keeps improving and
maintains its advantage throughout the one epoch of training.
This holds even though the baseline uses the native tokenizer of the target.
It reaches an acceptance length of 4.63 and 
a speedup of $3.59\times$ at the end of the epoch,
compared with 3.91 and $3.09\times$ for training from scratch.

These results show that reusing an existing drafter is more compute-efficient
than training a new one from scratch.
After a lightweight adaptation, the drafter already accelerates the new target.
It also serves as an effective initialization when more compute is available for training.

\subsection{Ablation Study}
\label{sec:ablation}
We ablate the components of DraftPort
by adapting Qwen3-4B-DFlash to Ministral-3-14B as in Section~\ref{sec:main_expt}.
Table~\ref{tab:ablation} shows the results on GSM8K, HumanEval, and MT-Bench under greedy decoding.
Appendix~\ref{app:ablation-variants} describes the variants in detail.

\begin{table}[!ht]
\centering
\caption{
Ablation of our method on Ministral-3-14B under greedy decoding.
Each row removes one component of our method.
GSM, HE, and MT denote GSM8K, HumanEval, and MT-Bench.
}
\label{tab:ablation}
\footnotesize
\setlength{\tabcolsep}{4.5pt}
\settowidth{\tauw}{3.62}\settowidth{\spw}{2.87$\times$}
\begin{adjustbox}{max width=\linewidth}
\begin{tabular}{l*{4}{>{\centering\arraybackslash}p{\tauw}}*{4}{>{\centering\arraybackslash}p{\spw}}}
\toprule
Variant & \multicolumn{4}{c}{Acceptance length} & \multicolumn{4}{c}{Speedup} \\
\cmidrule(lr){2-5}\cmidrule(lr){6-9}
 & \bh{GSM} & \bh{HE} & \bh{MT} & \bh{Avg.} & \bh{GSM} & \bh{HE} & \bh{MT} & \bh{Avg.} \\
\midrule
Ours & 3.62 & 3.66 & 2.73 & 3.34 & 2.87$\times$ & 2.80$\times$ & 1.81$\times$ & 2.49$\times$ \\
\midrule
\ding{55} Learned $\mathbf{W}, \mathbf{b}$ & 1.04 & 1.02 & 1.02 & 1.03 & 0.71$\times$ & 0.79$\times$ & 0.77$\times$ & 0.76$\times$ \\
\ding{55} Regression & 3.03 & 3.01 & 2.11 & 2.72 & 2.38$\times$ & 2.29$\times$ & 1.43$\times$ & 2.03$\times$ \\
\ding{55} End-index pairing & 3.21 & 3.56 & 2.56 & 3.11 & 2.50$\times$ & 2.69$\times$ & 1.70$\times$ & 2.30$\times$ \\
\bottomrule
\end{tabular}
\end{adjustbox}
\end{table}

\paragraph{Affine Mapping.}
We first replace the learned affine map with a random Gaussian projection.
Table~\ref{tab:ablation} shows that the average acceptance length drops to about 1, and the drafter provides no speedup.
The learned alignment is therefore crucial for producing useful context features.

A natural alternative to the regression objective in \eqref{eq:obj_stacked}
is to learn $\mathbf{W}$ and $\mathbf{b}$ with the original DFlash objective.
It minimizes the cross-entropy of the drafted tokens against the new target's responses \cite{dflash}.
We train $\mathbf{W}$ and $\mathbf{b}$ on the same 1024 calibration samples
and freeze the rest of the drafter.
As shown in Table~\ref{tab:ablation}, this variant reduces the average acceptance length from 3.34 to 2.72
and the average speedup from $2.49\times$ to $2.03\times$.
This suggests that matching the context features provides a richer training signal
than predicting draft tokens on a small calibration set.

\paragraph{Cross-Tokenizer Token Pairing.}
We ablate the end-index pairing
by replacing it with exact-span pairing,
which pairs two tokens only when they cover exactly the same characters.
On our 1024 calibration samples,
exact-span pairing pairs 92.4\% of the Qwen3-4B tokens with a Ministral-3-14B token,
while our end-index pairing pairs 97.1\%.
As shown in Table~\ref{tab:ablation},
exact-span pairing reduces the acceptance length by 0.10--0.41 on the three benchmarks.
These results support our pairing strategy in the cross-tokenizer setting.

\begin{figure}[t]
    \centering
    \includegraphics[width=0.72\linewidth]{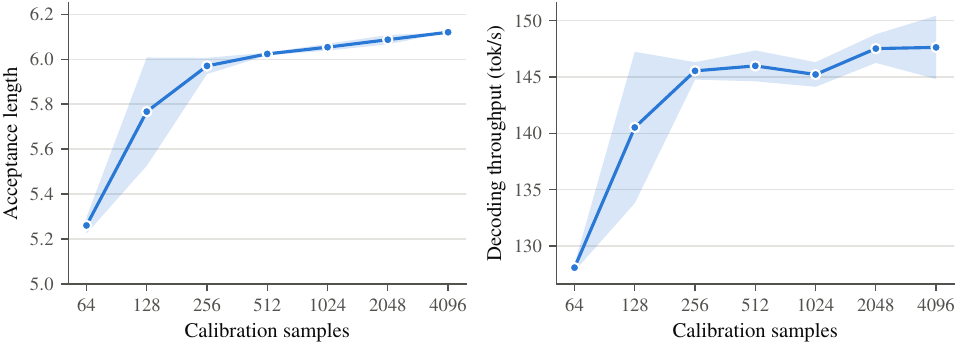}
    \caption{
        Acceptance length (Left) and decoding throughput (Right) of our method versus
        the number of calibration samples.
        Each point shows the mean over three independently sampled
        calibration sets. Shaded regions indicate $\pm$ one standard deviation.
    }
    \label{fig:data_scaling}
\end{figure}

\paragraph{Calibration Set Size.}
We vary the number of calibration samples from 64 to 4096
when adapting Qwen3-4B-DFlash to Qwen3-8B.
For each size, we repeat the experiment three times
with different random seeds for sampling the calibration set
and report the mean.
Figure~\ref{fig:data_scaling} shows that the acceptance length and throughput on GSM8K under greedy decoding
increase rapidly up to 256 samples and improve only slightly thereafter.
Our default of 1024 samples reaches about 98\% of the throughput with 4096 samples.
This is only 0.13\% of the 800K samples used to train DFlash \cite{dflash}.

\section{Conclusion}
\label{sec:conclusion}
We presented DraftPort, 
a simple method for reusing trained DFlash drafters on new target LLMs. 
It connects an existing drafter to a new target with an affine map on the hidden states, 
even when the two use different tokenizers. 
The adapted drafter accelerates the new target without any drafter training, 
and it is also a better starting point than random initialization when more compute is available. 

\bibliographystyle{plainnat}
\bibliography{main}

\newpage
\appendix

\section{Handling Chat-Template Tokens across Tokenizers}
\label{sec:template}
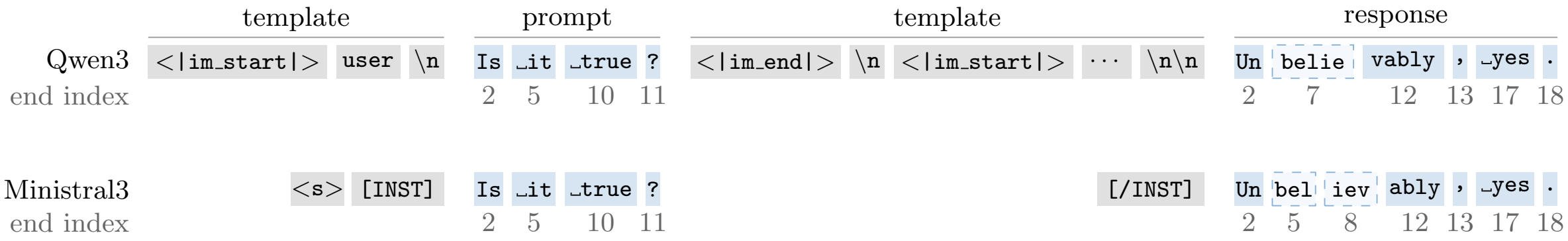
\begin{figure}[!ht]
\centering
\resizebox{\textwidth}{!}{%
\begin{tikzpicture}[
  every node/.style={font=\footnotesize\ttfamily, inner sep=0pt, minimum height=11pt, anchor=center},
  ftok/.style={fill=black!12},
  ctok/.style={fill=figblue!20},
  unp/.style={fill=figblue!5, draw=figblue!60, dashed},
  pair/.style={figblue, thick},
  seglabel/.style={font=\small\rmfamily, minimum height=0pt},
  segbrace/.style={black!40},
  idx/.style={font=\small\rmfamily, text=black!60, minimum height=0pt},
  rowlabel/.style={font=\small\rmfamily, anchor=east, minimum height=0pt},
]
\node[rowlabel] at (-6pt,0pt) {Qwen3};
\node[rowlabel] at (-6pt,-42pt) {Ministral3};
\node[idx, anchor=east] at (-6pt,-11pt) {end index};
\node[idx, anchor=east] at (-6pt,-53pt) {end index};
\node[ftok, minimum width=59.00pt] (s0q0) at (29.50pt,0.0pt) {\textless{}|im\_start|\textgreater{}};
\node[ftok, minimum width=21.00pt] (s0q1) at (72.50pt,0.0pt) {user};
\node[ftok, minimum width=11.50pt] (s0q2) at (91.75pt,0.0pt) {\textbackslash{}n};
\node[ftok, minimum width=16.25pt] (s0m0) at (55.88pt,-42.0pt) {\textless{}s\textgreater{}};
\node[ftok, minimum width=30.50pt] (s0m1) at (82.25pt,-42.0pt) {[INST]};
\node[seglabel] at (48.75pt,14.0pt) {template};
\draw[segbrace] (0.00pt,8.0pt) -- (97.50pt,8.0pt);
\node[ctok, minimum width=9.50pt] (s1q0) at (112.25pt,0.0pt) {Is};
\node[idx] at (112.25pt,-11.0pt) {2};
\node[ctok, minimum width=14.25pt] (s1q1) at (127.12pt,0.0pt) {\textvisiblespace{}it};
\node[idx] at (127.12pt,-11.0pt) {5};
\node[ctok, minimum width=23.75pt] (s1q2) at (149.12pt,0.0pt) {\textvisiblespace{}true};
\node[idx] at (149.12pt,-11.0pt) {10};
\node[ctok, minimum width=4.75pt] (s1q3) at (166.38pt,0.0pt) {?};
\node[idx] at (166.38pt,-11.0pt) {11};
\node[ctok, minimum width=9.50pt] (s1m0) at (112.25pt,-42.0pt) {Is};
\node[idx] at (112.25pt,-53.0pt) {2};
\node[ctok, minimum width=14.25pt] (s1m1) at (127.12pt,-42.0pt) {\textvisiblespace{}it};
\node[idx] at (127.12pt,-53.0pt) {5};
\node[ctok, minimum width=23.75pt] (s1m2) at (149.12pt,-42.0pt) {\textvisiblespace{}true};
\node[idx] at (149.12pt,-53.0pt) {10};
\node[ctok, minimum width=4.75pt] (s1m3) at (166.38pt,-42.0pt) {?};
\node[idx] at (166.38pt,-53.0pt) {11};
\node[seglabel] at (138.12pt,14.0pt) {prompt};
\draw[segbrace] (107.50pt,8.0pt) -- (168.75pt,8.0pt);
\node[ftok, minimum width=49.50pt] (s2q0) at (203.50pt,0.0pt) {\textless{}|im\_end|\textgreater{}};
\node[ftok, minimum width=11.50pt] (s2q1) at (237.00pt,0.0pt) {\textbackslash{}n};
\node[ftok, minimum width=59.00pt] (s2q2) at (275.25pt,0.0pt) {\textless{}|im\_start|\textgreater{}};
\node[ftok, minimum width=16.25pt] (s2q3) at (315.88pt,0.0pt) {$\cdots$};
\node[ftok, minimum width=21.00pt] (s2q4) at (337.50pt,0.0pt) {\textbackslash{}n\textbackslash{}n};
\node[ftok, minimum width=35.25pt] (s2m0) at (330.38pt,-42.0pt) {[/INST]};
\node[seglabel] at (263.38pt,14.0pt) {template};
\draw[segbrace] (178.75pt,8.0pt) -- (348.00pt,8.0pt);
\node[ctok, minimum width=9.50pt] (s3q0) at (362.75pt,0.0pt) {Un};
\node[idx] at (362.75pt,-11.0pt) {2};
\node[ctok, unp, minimum width=26.75pt] (s3q1) at (383.88pt,0.0pt) {belie};
\node[idx] at (383.88pt,-11.0pt) {7};
\node[ctok, minimum width=26.75pt] (s3q2) at (413.62pt,0.0pt) {vably};
\node[idx] at (413.62pt,-11.0pt) {12};
\node[ctok, minimum width=4.75pt] (s3q3) at (432.38pt,0.0pt) {,};
\node[idx] at (432.38pt,-11.0pt) {13};
\node[ctok, minimum width=19.00pt] (s3q4) at (447.25pt,0.0pt) {\textvisiblespace{}yes};
\node[idx] at (447.25pt,-11.0pt) {17};
\node[ctok, minimum width=4.75pt] (s3q5) at (462.12pt,0.0pt) {.};
\node[idx] at (462.12pt,-11.0pt) {18};
\node[ctok, minimum width=9.50pt] (s3m0) at (362.75pt,-42.0pt) {Un};
\node[idx] at (362.75pt,-53.0pt) {2};
\node[ctok, unp, minimum width=14.25pt] (s3m1) at (377.62pt,-42.0pt) {bel};
\node[idx] at (377.62pt,-53.0pt) {5};
\node[ctok, unp, minimum width=17.25pt] (s3m2) at (396.38pt,-42.0pt) {iev};
\node[idx] at (396.38pt,-53.0pt) {8};
\node[ctok, minimum width=19.00pt] (s3m3) at (417.50pt,-42.0pt) {ably};
\node[idx] at (417.50pt,-53.0pt) {12};
\node[ctok, minimum width=4.75pt] (s3m4) at (432.38pt,-42.0pt) {,};
\node[idx] at (432.38pt,-53.0pt) {13};
\node[ctok, minimum width=19.00pt] (s3m5) at (447.25pt,-42.0pt) {\textvisiblespace{}yes};
\node[idx] at (447.25pt,-53.0pt) {17};
\node[ctok, minimum width=4.75pt] (s3m6) at (462.12pt,-42.0pt) {.};
\node[idx] at (462.12pt,-53.0pt) {18};
\node[seglabel] at (411.25pt,14.0pt) {response};
\draw[segbrace] (358.00pt,8.0pt) -- (464.50pt,8.0pt);
\end{tikzpicture}}
\caption{The same prompt-response sample tokenized by Qwen3 and Ministral3 under their own chat templates.
Gray boxes are chat-template tokens and blue boxes are message tokens.
The number below each message token is the index of its last character within the message.
Dashed boxes are tokens whose index does not appear in the other sequence.}
\label{fig:xtok_template}
\end{figure}

Each target wraps the prompt and the response in its own chat template.
Figure~\ref{fig:xtok_template} shows one prompt-response sample under the templates of Qwen3 and Ministral3.
The template tokens of one target have no counterpart in the other sequence.
We therefore split each sample into message sections (i.e., prompt and response) and template sections.
In a message section, the two targets tokenize the same text.
We count the end index of each token from the start of its message section
and pair the tokens as in Section~\ref{sec:xtok}.

Inside a template section, the two targets read different text.
We pair only the last tokens of corresponding template sections,
since both close the template and mark the start of the same message.
For example, Qwen3's ``\texttt{\textbackslash n\textbackslash n}'' token
is paired with Ministral3's ``\texttt{[/INST]}'' token in the second template section,
as shown in Figure~\ref{fig:xtok_template}.
At inference, the other template positions of the source target have no paired tokens from the new target.
The source template is the same for every prompt.
So the drafter will read the same tokens
for those template positions across all prompts.
They should share similar semantics across prompts,
therefore we can pre-compute
'fixed hidden states' for these template position.
At each such position, we average the source hidden states $\mathbf{y}_t$ over the calibration set.
We pass this mean through \eqref{eq:ctx} and use the result as the context feature at that position.

As an ablation, we remove these template positions from the drafter's context instead of filling them with the mean.
The drafter then attends only to the paired positions.
These are the paired message tokens and the last token of each template section.
The other template tokens are dropped 
and not included in the drafter's context.
Table~\ref{tab:ablation_template} shows that excluding them lowers the acceptance length by 0.04--0.06 on the three benchmarks.
The template positions therefore have a small effect on performance.
Our default choice of filling them with 
averaged values
still performs slightly better.

\begin{table}[!ht]
\centering
\caption{
Ablation of the template mean when adapting Qwen3-4B-DFlash to Ministral-3-14B under greedy decoding.
Ours fills the unpaired template positions with the template mean.
The second row removes these positions from the drafter's context.
}
\label{tab:ablation_template}
\footnotesize
\setlength{\tabcolsep}{5pt}
\begin{adjustbox}{max width=\linewidth}
\begin{tabular}{l*{8}{c}}
\toprule
Variant & \multicolumn{4}{c}{Acceptance length} & \multicolumn{4}{c}{Speedup} \\
\cmidrule(lr){2-5}\cmidrule(lr){6-9}
 & GSM8K & HumanEval & MT-Bench & Average & GSM8K & HumanEval & MT-Bench & Average \\
\midrule
Ours & 3.62 & 3.66 & 2.73 & 3.34 & 2.87$\times$ & 2.80$\times$ & 1.81$\times$ & 2.49$\times$ \\
\ding{55} Template mean & 3.56 & 3.62 & 2.67 & 3.28 & 2.77$\times$ & 2.73$\times$ & 1.76$\times$ & 2.42$\times$ \\
\bottomrule
\end{tabular}
\end{adjustbox}
\end{table}

\section{Experimental Details}

\subsection{Calibration Data}
We sample the calibration prompts from the four English task splits 
of \texttt{Nemotron-Post-Training-Dataset-v2} \cite{nemotronnano2}, 
namely chat, math, code, and STEM.
We first draw 1024 prompts from each split with random seed 0.
We drop prompts longer than 4000 characters.
We then randomly select 1024 prompts from the remaining ones.
The calibration set therefore covers the four tasks in roughly equal proportions.
The new target generates a response to each prompt with greedy decoding,
with a maximum generation length of 256 tokens.
We disable the thinking mode of all target models, following DFlash \cite{dflash}.

\subsection{Evaluation}
Following the evaluation code of DFlash \cite{dflash}, we evaluate on 128 prompts from each benchmark.
These prompts are randomly sampled with a fixed seed, and all methods use the same prompts.
For benchmarks with fewer than 128 prompts, we use all of them.
We limit generation to 2048 new tokens per prompt.
For prompt $i$, let $N_i$ be the number of generated tokens and $R_i$ the number of verification rounds.
We measure the average acceptance length as
\[
\mathrm{Acceptance\ length} = \frac{1}{P}\sum_{i=1}^{P}\frac{N_i}{R_i},
\]
where $P$ is the number of prompts.
This includes both accepted draft tokens and the bonus token generated by the target in each round, 
consistent with DFlash's definition \cite{dflash}.
We measure speedup as the ratio of the decoding throughput of speculative decoding to that of autoregressive (AR) decoding:
\[
\mathrm{Speedup}
= \frac{\sum_i N_i \,/\, \sum_i D_i}
{\sum_i N_i^{\mathrm{AR}} \,/\, \sum_i D_i^{\mathrm{AR}}},
\]
where $D_i$ denotes the generation time for prompt $i$.

We disable the thinking mode at evaluation, following DFlash \cite{dflash}.
All speed measurements use NVIDIA RTX A6000 GPUs with batch size 1.
We run Qwen3.6-27B on two GPUs with tensor parallelism because it does not fit in the memory of one GPU.
All other targets run on a single GPU.
We use Transformers \cite{hf-transformers} as the decoding backend for all targets except Qwen3.5 and Qwen3.6.
For Qwen3.5 and Qwen3.6, we use SGLang \cite{sglang},
to support the state rollback in their linear attention layers.

\subsection{Baselines}
All AR drafters propose 4 tokens per round.
For standard speculative decoding (SD),
we use the assisted generation of Transformers with Ministral-3-3B as the drafter.
It keeps the default confidence-based early stop setting.
For the standalone DLM drafter, 
we use SDAR-1.7B-b16 \cite{sdar}, with its default block size of 16.
This model use the same tokenizer as Qwen3-0.6B.

For TLI, we use its implementation in Transformers.
The drafter proposes only tokens in the intersection of the two vocabularies.
For TokenTiming, we port the dynamic time warping alignment from its official code.
We use the default window size of 32.

OmniDraft has no public code, thus we reimplement it.
The original method adapts the drafter online on the prompts it serves.
We separate adaptation from evaluation to avoid updating the drafter on evaluation data.
Instead, we adapt the drafters offline by fine-tuning it on a calibration set of samples.
For a fair comparison, we use the same 1024 calibration samples as our method.
We fully fine-tune the AR drafter using AdamW with a learning rate of $10^{-4}$, a weight decay of 0.01, 
and an effective batch size of 8 samples.
For SDAR-1.7B-b16, 
we use a learning rate of $10^{-5}$, while keeping the other hyperparameters the same,
as we found that a larger learning rate causes loss divergence.
We train for one epoch and set the n-gram loss weight to 0.2, matching the original online setting in the paper \cite{omnidraft}.
Both the drafter and its n-gram cache are frozen before evaluation.

\subsection{Ablation Variants}
\label{app:ablation-variants}
We describe the two variants of the affine mapping in Section~\ref{sec:ablation}.
The random projection produces context features of the correct dimension.
Its entries are drawn independently from the standard normal distribution $\mathcal{N}(0, 1)$.

In the second variant, we train $\mathbf{W}$ and $\mathbf{b}$ with the original DFlash objective
and keep the rest of the drafter frozen.
Since Ministral-3-14B and Qwen3-4B-DFlash use different tokenizers,
the calibration responses generated by Ministral-3-14B cannot directly serve as training labels for the drafter.
We therefore re-tokenize the response text with the Qwen3-4B tokenizer
and use the resulting tokens as the labels.
For the context features,
we pair the Qwen3-4B and Ministral-3-14B tokens by their end indices as in Section~\ref{sec:xtok}.

We initialize $\mathbf{W}$ from $\mathcal{N}(0, 0.02^2)$ and $\mathbf{b}$ with zeros.
We use SpecForge's implementation of the DFlash loss \cite{specforge} and train with AdamW.
We train on 80\% of the 1024 calibration samples and hold out the remaining 20\%.
We select the learning rate from $\{10^{-4}, 3\times10^{-4}, 10^{-3}, 3\times10^{-3}\}$
and the checkpoint by the acceptance length estimated on the held-out samples.
The selected learning rate is $3\times10^{-3}$.

\subsection{Comparison with Training from Scratch}
\label{app:frontier}
We describe the training setup of the comparison in Section~\ref{sec:frontier}.
Both methods train on the chat, math, code, and STEM splits of
\texttt{Nemotron-Post-Training-Dataset-v2} \cite{nemotronnano2}.
We keep the samples without reasoning traces, drop prompts longer than 4000 characters,
and exclude the prompts of our calibration set.
This leaves 838K samples, which both methods read in the same order.
We truncate each sample to 2048 tokens.
Due to limited computational resources, we use the responses provided by the dataset
instead of regenerating them with Ministral-3-14B.

For a fair comparison, the from-scratch baseline uses the same drafter architecture and hidden size (2560) as Qwen3-4B-DFlash.
It uses the native token embedding and LM head of Ministral-3-14B, which have a hidden size of 5120.
We therefore add two linear projections between the two sizes,
one after the token embedding and one before the LM head.
They add 26.2M parameters.
The baseline thus has 596.4M trainable parameters, only 4.6\% more than the 570.2M of our drafter.
The token embeddings and LM heads of both drafters are frozen.

We train both drafters with the DFlash loss in SpecForge \cite{specforge},
using AdamW and a batch size of 8.
The learning rate is constant after 64 warmup steps.
We use $6\times10^{-4}$ for the baseline, following the default of SpecForge,
and $10^{-4}$ for our method.

Table~\ref{tab:cost} lists the compute and peak GPU memory of the three stages of our adaptation,
which are generating the calibration responses, extracting the paired hidden states,
and solving \eqref{eq:obj_stacked}.

\begin{table}[!ht]
\centering
\caption{
    Compute cost of adapting Qwen3-4B-DFlash to Ministral-3-14B.
    GPU-time is measured on RTX A6000 GPUs.
    VRAM is the peak memory per GPU.
}
\label{tab:cost}
\footnotesize
\renewcommand{\arraystretch}{0.95}
\begin{tabular}{lrr}
\toprule
Stage & GPU-time & VRAM \\
\midrule
Generation & 39.8 min & 29.8 GB \\
Extraction & 6.4 min & 35.1 GB \\
Solving & 29.6 min & 25.2 GB \\
\midrule
Total & 75.7 min & 35.1 GB \\
\bottomrule
\end{tabular}
\end{table}

\subsection{Drafter Models}
\label{app:drafter-sizes}

Table~\ref{tab:drafter-sizes} lists the type, parameter count, and Hugging Face checkpoint
of each drafter used in our experiments.
The parameter count is that of the released checkpoint.
It covers all drafter modules and the LM head,
including the additional modules of DSpark and DFlash2.
It excludes the token embedding, which is only a table lookup.
For VLM drafters, it also includes the vision encoder.

The released DSpark and DFlash2 checkpoints use block sizes of 7 and 9 by default.
For a fair comparison, we run both with a block size of 16 in all experiments,
the same as Qwen3-4B-DFlash and the other DFlash drafters.
All adapted drafters then propose the same number of draft tokens per round
and verify them at the same target cost.
Differences in their acceptance lengths and speedups thus reflect the drafters themselves
rather than their draft lengths.

\begin{table}[!ht]
    \centering
    \caption{Drafters used in our experiments.
    Checkpoint is the Hugging Face model ID.}
    \label{tab:drafter-sizes}
    \footnotesize
    \setlength{\tabcolsep}{5pt}
    \begin{tabular}{lccl}
    \toprule
    Drafter & Type & Params & Checkpoint \\
    \midrule
    Qwen3-0.6B & AR & 0.6B & \texttt{Qwen/Qwen3-0.6B} \\
    Llama-3.2-1B & AR & 1.2B & \texttt{meta-llama/Llama-3.2-1B-Instruct} \\
    Ministral-3-3B & VLM (AR) & 3.8B & \texttt{mistralai/Ministral-3-3B-Instruct-2512} \\
    InternVL3.5-1B & VLM (AR) & 0.9B & \texttt{OpenGVLab/InternVL3\_5-1B-HF} \\
    SDAR-1.7B-b16 & DLM & 1.7B & \texttt{JetLM/SDAR-1.7B-Chat-b16} \\
    \midrule
    Qwen3-4B-DFlash & DFlash & 0.9B & \texttt{z-lab/Qwen3-4B-DFlash-b16} \\
    Qwen3-4B-DSpark & DFlash variant & 1.0B & \texttt{deepseek-ai/dspark\_qwen3\_4b\_block7} \\
    Qwen3-4B-DFlash2 & DFlash variant & 1.0B & \texttt{RedHatAI/Qwen3-4B-speculator.dflash2} \\
    Qwen3-8B-DFlash & DFlash & 1.7B & \texttt{z-lab/Qwen3-8B-DFlash-b16} \\
    Qwen3.5-4B-DFlash & DFlash & 1.3B & \texttt{z-lab/Qwen3.5-4B-DFlash} \\
    Qwen3.5-9B-DFlash & DFlash & 2.3B & \texttt{z-lab/Qwen3.5-9B-DFlash} \\
    Qwen3.6-27B-DFlash & DFlash & 3.0B & \texttt{z-lab/Qwen3.6-27B-DFlash} \\
    \bottomrule
\end{tabular}
\end{table}

\paragraph{Parameter count after adaptation.}
Our method replaces the context projection $\mathbf{W}_c \in \mathbb{R}^{d \times Kd}$ of the released drafter
with the affine mapping $(\mathbf{W}, \mathbf{b})$,
where $\mathbf{W} \in \mathbb{R}^{d \times Kd'}$ and $\mathbf{b} \in \mathbb{R}^{d}$.
All other modules remain unchanged.
The adapted drafter therefore has $Kd(d'-d) + d$ more parameters than the released one.
Table~\ref{tab:adapted-sizes} shows that this increase is only 1.5--4.1\% across all adaptations in our experiments.

\begin{table}[!ht]
    \centering
    \caption{Parameter counts of the drafters before and after adaptation.}
    \label{tab:adapted-sizes}
    \footnotesize
    \setlength{\tabcolsep}{5pt}
    \begin{tabular}{llccc}
    \toprule
    Drafter & New target & Released & Adapted & Increase \\
    \midrule
    Qwen3-4B-DFlash & Ministral-3-14B & 926.4M & 959.2M & +32.8M (3.5\%) \\
    Qwen3-4B-DSpark & Ministral-3-14B & 1{,}004.2M & 1{,}036.9M & +32.8M (3.3\%) \\
    Qwen3-4B-DFlash2 & Ministral-3-14B & 1{,}021.3M & 1{,}054.1M & +32.8M (3.2\%) \\
    Qwen3-4B-DFlash & Qwen3-8B & 926.4M & 946.0M & +19.7M (2.1\%) \\
    Qwen3.5-4B-DFlash & Qwen3.5-9B & 1{,}270.1M & 1{,}301.6M & +31.5M (2.5\%) \\
    Qwen3.5-4B-DFlash & Qwen3.6-27B & 1{,}270.1M & 1{,}322.6M & +52.4M (4.1\%) \\
    Qwen3.5-9B-DFlash & Qwen3.6-27B & 2{,}309.0M & 2{,}342.6M & +33.6M (1.5\%) \\
    \bottomrule
    \end{tabular}
\end{table}

\section{Additional Results}
\subsection{Vision-Language Benchmark Results on Qwen3.5-9B and Qwen3.6-27B}
\label{sec:released_vlm}
We further evaluate the adapted drafters of Section~\ref{sec:main_expt_ref} on the vision-language benchmarks.
Qwen3-8B is a text-only model and is not evaluated here.
We use the same learned $(\mathbf{W}, \mathbf{b})$ as in Table \ref{tab:released} to adapt the released drafters to the new targets.
They are learned on text-only calibration data.
At inference, the target's hidden states at image positions enter the drafter's context through the same learned maps.

Table~\ref{tab:released_vlm} shows the results.
Our method retains $87$--$93\%$ of the reference average acceptance length and $92$--$99\%$ of the reference average speedup.
These ratios are slightly lower than those on the text benchmarks.
On Qwen3.5-9B, the adapted Qwen3.5-4B-DFlash retains $98$--$99\%$ of the reference speedup.
On Qwen3.6-27B, the adapted drafters retain $92$--$96\%$.

\begin{table}[!ht]
\centering
\caption{Acceptance lengths and decoding speedups for Qwen targets with released DFlash drafters on vision-language benchmarks under greedy decoding ($T=0$) and stochastic sampling ($T=1$). For each target, the first row is its released DFlash drafter, which serves as the \refcell{reference}. The remaining rows are DFlash drafters released for other models, adapted to the target with our method. Speedup is wall-clock speedup over autoregressive decoding. CQA, MV, and MMT denote ChartQA, MathVista, and MM-MT-Bench.}
\label{tab:released_vlm}
\footnotesize
\setlength{\tabcolsep}{4.5pt}
\settowidth{\tauw}{11.62}\settowidth{\spw}{6.65$\times$}
\begin{adjustbox}{max width=\linewidth}
\begin{tabular}{ll*{4}{>{\centering\arraybackslash}p{\tauw}}*{4}{>{\centering\arraybackslash}p{\spw}}}
\toprule
Target & Drafter & \multicolumn{4}{c}{Acceptance length} & \multicolumn{4}{c}{Speedup} \\
\cmidrule(lr){3-6}\cmidrule(lr){7-10}
 & & \bh{CQA} & \bh{MV} & \bh{MMT} & \bh{Avg.} & \bh{CQA} & \bh{MV} & \bh{MMT} & \bh{Avg.} \\
\midrule
\multicolumn{10}{l}{Temperature = 0} \\
\midrule
Qwen3.5-9B & \refcell{Qwen3.5-9B-DFlash} & \refcell{4.62} & \refcell{4.46} & \refcell{4.21} & \refcell{4.43} & \refcell{2.79$\times$} & \refcell{2.64$\times$} & \refcell{2.48$\times$} & \refcell{2.64$\times$} \\
 & Qwen3.5-4B-DFlash & 4.17 & 4.04 & 3.80 & 4.00 & 2.71$\times$ & 2.62$\times$ & 2.44$\times$ & 2.59$\times$ \\
\cmidrule(l){1-10}
Qwen3.6-27B & \refcell{Qwen3.6-27B-DFlash} & \refcell{4.42} & \refcell{4.18} & \refcell{4.02} & \refcell{4.21} & \refcell{2.83$\times$} & \refcell{2.73$\times$} & \refcell{2.61$\times$} & \refcell{2.72$\times$} \\
 & Qwen3.5-4B-DFlash & 3.92 & 3.77 & 3.48 & 3.72 & 2.66$\times$ & 2.52$\times$ & 2.40$\times$ & 2.53$\times$ \\
 & Qwen3.5-9B-DFlash & 4.04 & 3.97 & 3.71 & 3.91 & 2.71$\times$ & 2.61$\times$ & 2.46$\times$ & 2.59$\times$ \\
\midrule
\multicolumn{10}{l}{Temperature = 1} \\
\midrule
Qwen3.5-9B & \refcell{Qwen3.5-9B-DFlash} & \refcell{4.39} & \refcell{4.11} & \refcell{3.64} & \refcell{4.05} & \refcell{2.67$\times$} & \refcell{2.36$\times$} & \refcell{2.20$\times$} & \refcell{2.41$\times$} \\
 & Qwen3.5-4B-DFlash & 4.07 & 3.80 & 3.31 & 3.73 & 2.57$\times$ & 2.43$\times$ & 2.18$\times$ & 2.39$\times$ \\
\cmidrule(l){1-10}
Qwen3.6-27B & \refcell{Qwen3.6-27B-DFlash} & \refcell{4.25} & \refcell{3.95} & \refcell{3.73} & \refcell{3.98} & \refcell{2.60$\times$} & \refcell{2.54$\times$} & \refcell{2.40$\times$} & \refcell{2.51$\times$} \\
 & Qwen3.5-4B-DFlash & 3.69 & 3.52 & 3.15 & 3.45 & 2.48$\times$ & 2.30$\times$ & 2.17$\times$ & 2.32$\times$ \\
 & Qwen3.5-9B-DFlash & 4.02 & 3.77 & 3.33 & 3.71 & 2.55$\times$ & 2.45$\times$ & 2.24$\times$ & 2.41$\times$ \\
\bottomrule
\end{tabular}
\end{adjustbox}
\end{table}

\subsection{Decoding Time Breakdown}
\label{sec:time_breakdown}
\begin{figure}[!ht]
    \centering
    \includegraphics[width=0.75\linewidth]{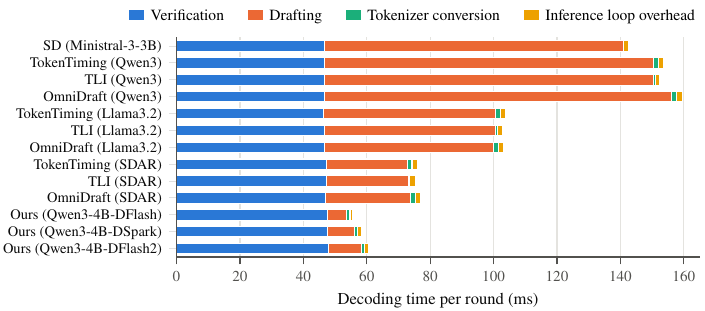}
    \caption{
        Decoding time per draft-and-verify round on Ministral-3-14B (GSM8K, $T=1$, batch size 1).
        Qwen3, Llama3.2, and SDAR denote the drafters Qwen3-0.6B, Llama-3.2-1B, and SDAR-1.7B-b16.
    }
    \label{fig:time_round}
\end{figure}

We further measure the decoding time of each draft-and-verify round on GSM8K and break it down by stage
for the drafters in Table~\ref{tab:ministral}.
Figure~\ref{fig:time_round} shows that
verification takes about one target forward pass per round for every method,
even though ours verifies 16 tokens, compared to 4 tokens for AR drafters.
Drafting accounts for 52--69\% of each round for the AR baselines,
about 34\% for the SDAR baselines,
and only 11--17\% for our adapted drafters.
Tokenizer conversion takes only 1.1--1.2 ms, about 2\% of round time for our adapted drafters.
It includes pairing tokens
by their end indices and re-tokenizing the proposed tokens for verification.

\subsection{Effect of \texorpdfstring{$\lambda$}{lambda} Selection}
\label{sec:lambda}
\begin{figure}[!ht]
\centering
\includegraphics[width=0.6\linewidth]{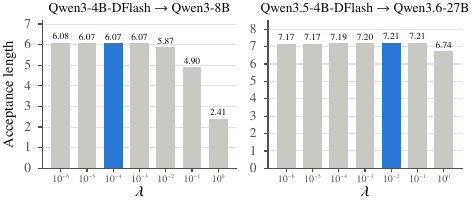}
\caption{
Acceptance length on GSM8K versus the ridge regularization weight $\lambda$ under greedy decoding.
Blue bars mark the $\lambda$ selected on the held-out calibration split.
Left: Qwen3-4B-DFlash adapted to Qwen3-8B.
Right: Qwen3.5-4B-DFlash adapted to Qwen3.6-27B.
}
\label{fig:lambda}
\end{figure}

In this experiment,
we ablate the $\lambda$ selection strategy when solving for the affine map.
Figure~\ref{fig:lambda} shows the average acceptance length for every $\lambda$ in our grid on two different targets.
As can be seen, most values of $\lambda$ give similar acceptance lengths, while
some values reduce the acceptance length sharply.
The best range of $\lambda$ differs across targets.
For example, $\lambda=10^{-1}$ is the best value for Qwen3.6-27B,
while it is worse than all smaller values for Qwen3-8B.
Our selection on held-out samples requires no target-specific manual tuning 
and stays within 0.03 of the best acceptance length in every setting.

\end{document}